%% file: main.tex
\documentclass[10pt,twocolumn,letterpaper]{article}

\usepackage[pagenumbers]{cvpr} % arXiv version with page numbers

\input{preamble}

\definecolor{cvprblue}{rgb}{0.21,0.49,0.74}
\usepackage[pagebackref,breaklinks,colorlinks,allcolors=cvprblue,pdftitle={Done or Gone Wrong, at a Glance: An Online Judge for Closed-Loop Embodied Agents},pdfauthor={Xudong Li, Wenqi Guo, Yingxiang Xu, Xueyuan Wei, Kaiwen Song, Xijie Yang, Junting Dong, Haoyu Guo, Chunhua Shen, Mulin Yu, Tao Lu}]{hyperref}

\title{Done or Gone Wrong, at a Glance:\\An Online Judge for Closed-Loop Embodied Agents}

\author{
Xudong Li$^{2,1}$\hspace{0.8em}
Wenqi Guo$^{3,1}$\hspace{0.8em}
Yingxiang Xu$^{4,1}$\hspace{0.8em}
Xueyuan Wei$^{1}$\hspace{0.8em}
Kaiwen Song$^{1,5}$\hspace{0.8em}
Xijie Yang$^{4,1}$ \\
Junting Dong$^{1}$\hspace{0.8em}
Haoyu Guo$^{1}$\hspace{0.8em}
Chunhua Shen$^{4,1}$\hspace{0.8em}
Mulin Yu$^{1,\dagger}$\hspace{0.8em}
Tao Lu$^{1,\dagger}$ \\[4pt]
\normalsize $^{1}$Shanghai Artificial Intelligence Laboratory \quad $^{2}$Fudan University \quad $^{3}$Tsinghua University \\
\normalsize $^{4}$Zhejiang University \quad $^{5}$University of Science and Technology of China \quad $^{\dagger}$Corresponding authors \\[4pt]
{\small Project Page: \url{https://jackie-li-0228.github.io/glancer-page/}} \\[2pt]
{\small Code \& Models: \url{https://github.com/Jackie-Li-0228/Glancer}}
}

\begin{document}

\twocolumn[{%
\renewcommand\twocolumn[1][]{#1}%
\maketitle
\vspace{-3em}

\begin{center}
  \centering
  \includegraphics[width=1\linewidth]{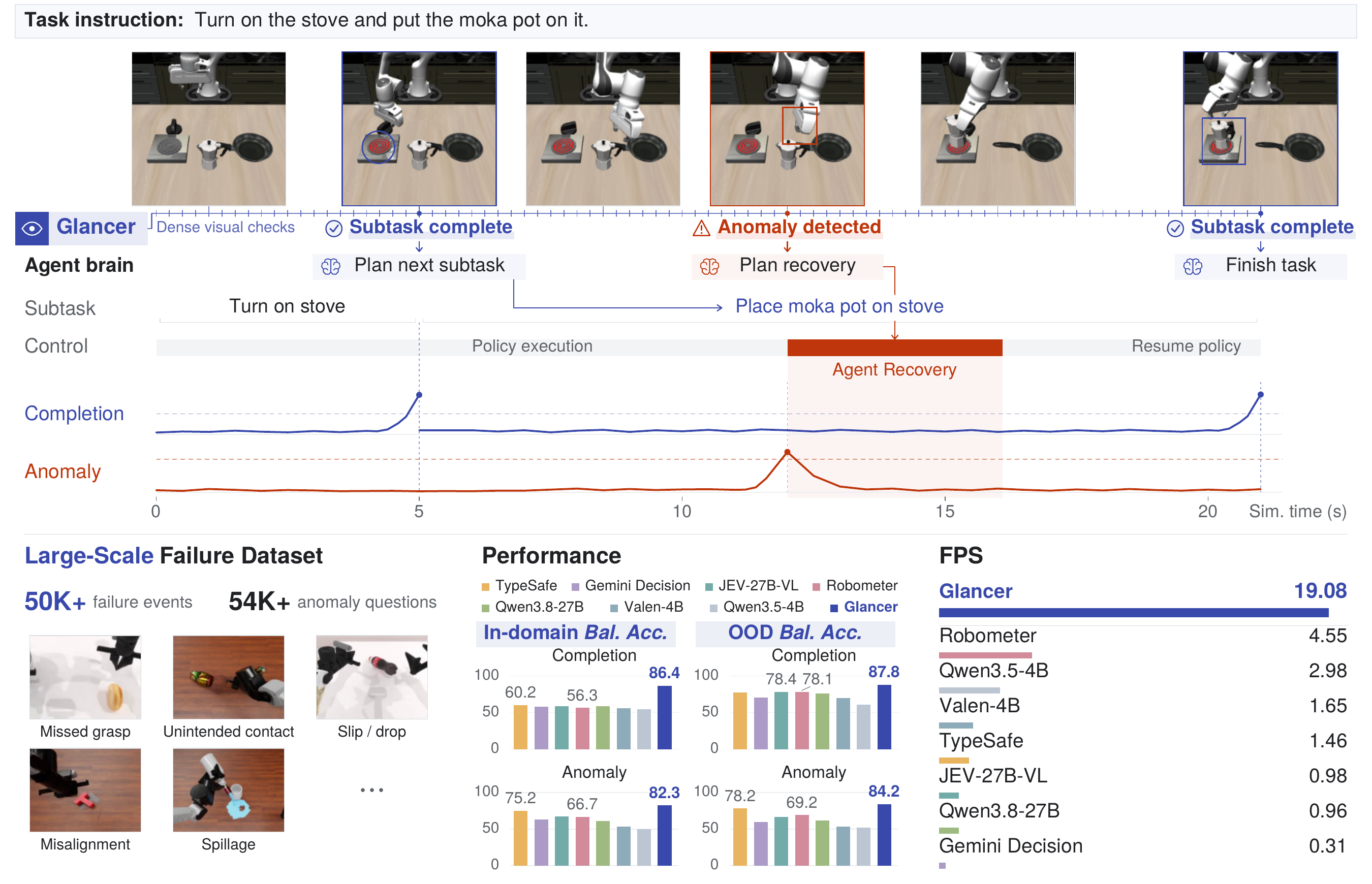}
  \captionof{figure}{\textbf{\jev in a closed-loop embodied agent.}
  \textbf{Top:} \jev monitors recent camera frames online and flags subtask completion or execution anomalies, calling the brain only for the next subtask or recovery.
  \textbf{Bottom left:} our temporally labeled failure dataset (50K+ failure events, 54K+ anomaly questions, over $30\times$ RoboVAD~\cite{dura2026robovad}).
  \textbf{Bottom middle:} in-distribution and out-of-distribution balanced accuracy across completion and anomaly benchmarks (Tabs.~\ref{tab:main} and~\ref{tab:ood}).
  \textbf{Bottom right:} inference throughput on one A800 GPU (19.08\,FPS single-query; 34.5\,FPS in a closed-loop stream at 29.0\,ms/check).}
  \label{fig:teaser}
\end{center}
\vspace{0.1em}
}]

\input{sec/0_abstract}
\input{sec/1_intro}
\input{sec/2_related}
\input{sec/3_method}
\input{sec/4_experiments}
\input{sec/5_conclusion}

{
    \small
    \bibliographystyle{ieeenat_fullname}
    \bibliography{main}
}

\input{sec/X_appendix}

\end{document}

%% file: preamble.tex
\usepackage{microtype}
\usepackage{booktabs}
\usepackage{colortbl}
\usepackage{array}
\usepackage{multirow}
\usepackage{amsmath,amssymb}
\usepackage{xspace}
\usepackage{listings}
\usepackage{needspace}

\definecolor{deltatext}{RGB}{37,99,180}
\newcommand{\dl}[1]{{\fontsize{5.5}{6.5}\selectfont\kern1pt\textcolor{deltatext}{+#1}}}

\newcommand{\jev}{Glancer\xspace}

\input{numbers}

%% file: numbers.tex
\newcommand{\nRobotSources}{9}
\newcommand{\fprDemoNegB}{72.8}
\newcommand{\btShareComp}{67.6}
\newcommand{\btShareSpat}{15.0}
\newcommand{\btShareCaus}{10.0}
\newcommand{\btShareAnom}{2.4}
\newcommand{\btShareReplay}{5.0}
\newcommand{\btUniqComp}{2.80M}
\newcommand{\btUniqAnom}{54{,}372}
\newcommand{\btAnomNew}{17{,}774}
\newcommand{\nUnseenSub}{804}
\newcommand{\abSteps}{12{,}000}
\newcommand{\wfbRtSeenN}{736}
\newcommand{\wfbRtUnseenN}{119}
\newcommand{\qoneEt}{$-$0.6}
\newcommand{\qoneEtCI}{[$-$1.4, +0.3]}

%% file: sec/0_abstract.tex
\begin{abstract}
Closed-loop embodied agents that pair a large VLM brain with low-level skills must continuously answer two online questions during execution: \emph{is the current subtask complete}, and \emph{has something gone wrong}?
Invoking a frontier VLM brain for every check takes seconds or even minutes, failing in dynamic scenes requiring rapid responses.
We present \textbf{\jev}, a fast, policy-agnostic 4B online judge that unifies both checks under a single probabilistic interface, running at 29.0\,ms per check (34.5\,FPS) on one GPU via streaming inference acceleration.
To overcome the scarcity of execution-monitoring data and enable cross-embodiment transfer, we curate a training corpus combining 2.8M subtask-completion queries across 11 robot and egocentric sources with over 50K temporally labeled failure events (more than $30\times$ the scale of prior time-annotated failure datasets) and matched successful rollouts, alongside spatial, causal, and text-only judgment data.
Across offline benchmarks, \jev substantially outperforms frontier decision APIs, large open VLMs, and specialized robot reward models on both in-distribution and unseen robots and tasks without degrading general reasoning on average, and transfers zero-shot to real-robot rollouts with far fewer false alarms.
In closed-loop deployment, it bridges slow high-level reasoning and rapid online reaction, delivering substantial gains in Code-as-Policy failure recovery and real-time dynamic manipulation where slow periodic checking fails, showing that fast, high-frequency visual monitoring is essential for reliable closed-loop embodied agents.
We will release the model weights, failure dataset, evaluation suite, and accelerated inference code.
\end{abstract}

%% file: sec/1_intro.tex
\section{Introduction}
\label{sec:intro}

Embodied agents increasingly separate high-level reasoning from low-level control: a large VLM ``brain'' interprets open-ended instructions, synthesizes task plans or skill code, and orchestrates recovery, while low-level motion primitives or vision-language-action (VLA) policies execute each step~\cite{shi2025hirobot,fu2026capx,zhou2026gptgear,grid2026agentic}.
This hierarchy enables long-horizon generalization across unseen instructions and scenes, yet introduces a critical closed-loop bottleneck.
Once a skill begins executing, neither subtask completion nor an execution failure occurs at a predetermined time.
To act reliably in a changing physical world, the agent must repeatedly judge \emph{whether the current subtask is complete} and \emph{whether execution has gone wrong}, demanding frequent online visual checks.

Delegating these checks to the VLM brain is fundamentally too slow: a single query takes roughly 1\,s for 27B open models (Tab.~\ref{tab:main}) and seconds to minutes for frontier APIs~\cite{yang2026astranomy}, resulting in prohibitive latency or delayed reactions.
Offloading the checks to smaller general-purpose VLMs or existing decision models~\cite{almeida2026jev,autotrust2026jev27bvl,valen2026,google2026decisions} yields structured probabilities quickly, yet these models remain near chance on embodied subtask monitoring (54--60\% balanced accuracy).
Meanwhile, existing robot monitors either rely on task-specific kinematic or geometric checks rather than a general learned visual-semantic scorer~\cite{seek2026}, judge only post hoc~\cite{du2023successvqa,ma2024gvl}, emit free-text explanations too slowly for online loops~\cite{duan2024aha,lu2025robofac}, train single-domain verifiers without failure supervision~\cite{roboduo2026}, or rely on policy-specific hidden states or actions~\cite{agia2024sentinel,gu2025safe,roemer2025fiper}.

We present \textbf{\jev}, a 4B-parameter online visual-semantic execution judge that offloads both checks from the VLM brain (Fig.~\ref{fig:teaser}).
\jev casts subtask completion and execution anomaly detection into one causal online query: given a judgment type, brief task context, and recent RGB frames up to the current time $t$ (with no future frames), it returns a normalized probability $p_t \in [0,1]$ in a single forward pass.
The agent thresholds $p_t$ directly without parsing free text, calling the brain only to advance the subgoal or handle anomalies.
In an embodied agent, \jev thus bridges fast low-level execution and slow high-level reasoning, allowing the system to promptly detect subtask completion and execution anomalies and invoke high-level replanning or recovery only when needed.

Training an accurate, policy-agnostic online judge requires temporally grounded supervision at scale, which is particularly scarce for execution failures.
We curate a training corpus combining \textbf{2.80M subtask-completion queries} across 9 robot and 2 egocentric datasets with \textbf{50{,}817 temporally localized failure events}---over $30\times$ the scale of RoboVAD~\cite{dura2026robovad}, the largest prior time-annotated robot failure dataset---assembled from public RoboDojo rollouts and new rollouts collected with four open VLA policies on RoboTwin~2.0 and RoboCasa.
Pairing these events with policy-, task-, and time-matched successful rollouts yields 54{,}372 anomaly queries (verified by a blind 500-window human audit), which we mix with 30.0\% spatial, causal, and text-only judgment data to preserve general reasoning and drive out-of-distribution (OOD) transfer.

For real-time deployment inside a control loop, we combine GPU kernel optimization and static CUDA Graphs with streaming visual and KV caching across overlapping frame windows.
On one A800 GPU, this accelerates \jev to \textbf{52.4\,ms} per standalone query (19.08\,FPS) and \textbf{29.0\,ms} per check in a closed-loop stream (\textbf{34.5\,FPS}, $7.3\times$ speedup), unlocking real-time, closed-loop visual judging at control-loop frequencies.

Across 17{,}498 offline test questions, \jev lifts its 4B base model by over +30 points to outperform all six open and frontier baselines in distribution and on nearly every unseen robot and task while improving general spatial/causal reasoning (55.9\% $\rightarrow$ 60.0\%).
Zero-shot on 173 real-robot ARX AC-One rollouts, it detects 24/27 severe failures at fixed threshold 0.95 (vs.\ 0/27 for all other VLMs) and cuts false alarms by over $16\times$ under a matched severe-recall threshold sweep (2.4\% vs.\ 38.9\%); in closed-loop deployment, it lifts CaP-X recovery by +11/+22 points and reaches 82\% on real-time RoboDyna LoadTrain where periodic frontier checking scores 0\% (alongside LIBERO-10 VLA gating diagnostics).

\noindent In summary, our main contributions are:
\begin{enumerate}
  \item \textbf{Unified online judge and 29\,ms streaming architecture.} We cast subtask completion and execution anomaly detection as one single-pass probabilistic visual query, train a 4B policy-agnostic judge (\jev), and accelerate it to 29.0\,ms/check in closed-loop streams, with accuracy close to the full-resolution model on most test sets.
  \item \textbf{Large-scale temporally grounded monitoring corpus.} We build a 2.80M completion and 54{,}372 anomaly training corpus anchored by 50{,}817 temporally localized failure events ($>30\times$ RoboVAD~\cite{dura2026robovad}, the largest prior time-annotated failure dataset), validated by a blind human label audit.
  \item \textbf{Offline, zero-shot real-robot, and closed-loop validation.} \jev outperforms all six baselines on nearly every unseen robot and task, transfers zero-shot to offline ARX AC-One rollouts with over $16\times$ fewer false alarms on severe failures under a matched threshold sweep, and delivers substantial closed-loop gains in Code-as-Policy recovery and real-time dynamic manipulation alongside systematic ablations and diagnostics.
\end{enumerate}

%% file: sec/2_related.tex
\section{Related Work}
\label{sec:related}

\paragraph{VLM-guided embodied agents and closed-loop monitors.}
Embodied foundation models use VLM backbones for spatial perception, physical reasoning, and action prediction~\cite{brohan2023rt2,kim2024openvla,ji2025robobrain,nvidia2025cosmosreason1}.
To scale to long-horizon manipulation, hierarchical agents pair a VLM brain for planning and replanning with low-level skills~\cite{ahn2022saycan,huang2022innermonologue,shi2025hirobot,tan2025roboos,li2026roboclaw,grid2026agentic}, while code-generating agents synthesize executable skill programs~\cite{liang2023codeaspolicies,fu2026capx}.
Because invoking a frontier VLM takes seconds to minutes~\cite{yang2026astranomy}, recent systems offload runtime verification from the brain.
RoboDuo~\cite{roboduo2026} embeds a 2B completion verifier inside retry loops, but trains exclusively on LIBERO without failure supervision.
Code-as-Monitor~\cite{zhou2025codeasmonitor} compiles spatio-temporal constraints into monitoring code but requires RGB-D inputs and heavy object-tracking pipelines.
SEEK~\cite{seek2026} pairs pure-RGB Code-as-Policy with task-specific geometric predicates, kinematic rules (stalling, oscillation, lack of motion), and test lifts, rather than a general learned RGB--text judge for arbitrary visual-semantic states.
\jev complements these agent frameworks as a fast, pure-RGB visual-semantic judge that covers both subtask completion and execution anomalies in a single model.

\paragraph{Learned verifiers, reward models, and failure detectors.}
A large body of work trains visual critics for robot manipulation, but prior methods typically address only a subset of online monitoring requirements.
SuccessVQA~\cite{du2023successvqa} and GVL~\cite{ma2024gvl} focus on post-hoc episode evaluation or offline progress estimation rather than real-time mid-execution intervention; VLM-RM~\cite{rocamonde2024vlmrm} scores static single-frame goal alignment without temporal anomaly monitoring.
Agentic Robot~\cite{yang2025agenticrobot} queries a compact VLM periodically for subgoal completion without anomaly detection, while RoboMonitor~\cite{ajith2026robomonitor} relies on task-specific labeled episodes to fine-tune its phase-and-failure monitor.
Generative failure reasoners such as REFLECT~\cite{liu2023reflect}, AHA~\cite{duan2024aha}, RoboFAC~\cite{lu2025robofac}, and Guardian~\cite{pacaud2025guardian} decode text-based failure diagnoses that are too slow for control-frequency loops and omit subtask completion.
General robot reward models such as Robometer~\cite{liang2026robometer} predict per-frame progress and success, but incur high latency over full subtask histories (0.76\,s/call) and degrade on unseen domains or short online windows.
Conversely, runtime anomaly detectors such as SAFE~\cite{gu2025safe} and FIPER~\cite{roemer2025fiper} operate on policy-specific action distributions or hidden states; Sentinel~\cite{agia2024sentinel} similarly pairs policy-action consistency checks with slow VLM monitoring rather than providing a fast, purely visual policy-agnostic judge.
In contrast, \jev is a single policy-agnostic, open-vocabulary judge trained across 11 completion sources and over 50K time-annotated failure events, unifying both online checks from recent RGB frames in one forward pass at 29.0\,ms per streaming check.

\paragraph{Single-pass decision models.}
Recent decision models---including commercial APIs such as TypeSafe Jev~1.14~\cite{almeida2026jev}, Gemini Decision~\cite{google2026decisions}, and OpenAI Decisions~\cite{openai2026decision}, as well as open-weight models such as JEV-27B-VL~\cite{autotrust2026jev27bvl}, Valen-4B~\cite{valen2026}, VideoJev~\cite{zhu2026videojev}, JevK5~\cite{allebee2026jevk5}, decider~\cite{marosi2026decider}, and Jeff~\cite{geuter2026releasinginnerjevsimple}---demonstrate that extracting option probabilities from a single forward pass provides a clean, fast software interface without free-text parsing.
However, general-purpose decision models remain near chance on embodied subtask monitoring and struggle on robot execution failures.
\jev adapts the single-pass option-logit fine-tuning recipe of open decision models~\cite{allebee2026jevk5,marosi2026decider,geuter2026releasinginnerjevsimple} to multi-frame embodied visual monitoring, pairing it with large-scale temporally grounded robot data and streaming inference acceleration.

%% file: sec/3_method.tex
\section{Methodology}
\label{sec:method}

We first formalize both runtime checks under a single online query interface (Sec.~\ref{sec:problem}), then describe our training corpus and human label audit (Sec.~\ref{sec:data}), model architecture and training objective (Sec.~\ref{sec:model}), and streaming inference acceleration (Sec.~\ref{sec:accel}).

% ------------------------------------------------------------------
\subsection{Unified Online Execution Queries}
\label{sec:problem}

\begin{figure*}[t]
  \centering
  \includegraphics[width=0.92\linewidth]{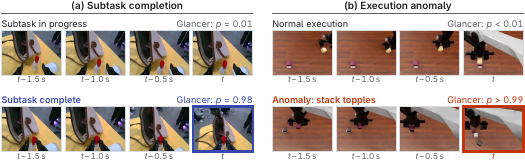}
  \caption{\textbf{Unified online query format.} Both checks map recent RGB frames up to time $t$ and concise text context to a scalar probability $p_t \in [0,1]$ in one forward pass: (a)~4 frames per native camera spaced 0.5\,s apart for subtask completion; (b)~8 frames spaced 0.25\,s apart for execution anomaly (4 representative frames shown).}
  \label{fig:queries}
\end{figure*}

Consider an embodied agent executing a task specified by a language instruction $I$, decomposed into subtasks by a high-level VLM brain.
Let $g$ denote the active subtask, $g_{<}$ the prior subtasks, and $o_{1:t}$ the RGB observations up to time $t$ from one or more cameras.
\jev casts both runtime checks as one causal visual query $q = (k, c, \phi_k(o_{1:t}))$ (Fig.~\ref{fig:queries}), where $k \in \{\mathrm{comp}, \mathrm{anom}\}$ specifies the judgment type, $c$ is a concise text context, and $\phi_k(o_{1:t})$ selects a short sliding window ending at $t$.
For \textbf{subtask completion} ($k{=}\mathrm{comp}$), $c$ includes $I$ (when available), $g_{<}$, and $g$, and $\phi_{\mathrm{comp}}$ takes 4 frames per native camera view spaced 0.5\,s apart ($[t{-}1.5\,\text{s}, t]$).
For \textbf{execution anomaly} ($k{=}\mathrm{anom}$), $c$ is $I$, and $\phi_{\mathrm{anom}}$ takes the last 8 frames spaced 0.25\,s apart ($[t{-}1.75\,\text{s}, t]$) to capture rapid physical failures such as slips, drops, collisions, or missed grasps.

Given $q$, \jev returns a scalar probability $p_t \in [0,1]$ in one forward pass: strictly \emph{online} (no future frames) and \emph{policy-agnostic} (pure RGB and text, without actions, proprioception, or hidden states).
Unfinished execution is distinct from failure: slow but nominal progress should yield low probability for both checks.
In closed-loop deployment, the agent thresholds $p_t$ directly without parsing free text, calling the brain only to advance to the next subgoal ($p_{\mathrm{comp}} \ge \tau_{\mathrm{comp}}$) or handle anomalies ($p_{\mathrm{anom}} \ge \tau_{\mathrm{anom}}$, optionally requiring $k$ consecutive checks).

% ------------------------------------------------------------------
\subsection{Training Corpus}
\label{sec:data}

Training a single compact VLM to judge both subtask completion and execution anomalies across unseen robots and tasks requires temporally grounded supervision at scale, balanced with general visual-reasoning data to prevent catastrophic forgetting.
Tab.~\ref{tab:data} summarizes our training mixture by capability; full per-source counts and sampling details are provided in Appendix~\ref{supp:data}.

\begin{table}[t]
  \centering
  \caption{\textbf{Training corpus mixture} by capability (share of training samples up to the 12{,}000-step checkpoint). Per-source counts and sampling weights appear in Appendix~\ref{supp:data}.}
  \label{tab:data}
  \footnotesize
  \setlength{\tabcolsep}{3pt}
  \begin{tabular}{@{}llr@{}}
    \toprule
    Capability & Sources & Share \\
    \midrule
    Subtask completion & 9 robot + 2 ego.\ (2.80M) & \btShareComp\% \\
    Execution anomaly & RoboDojo + our rollouts (54.4K) & \btShareAnom\% \\
    Spatial reasoning & 5 public datasets & \btShareSpat\% \\
    Causal / physical & 5 public datasets & \btShareCaus\% \\
    Text-only judgment & JEV Distill Corpus v3 & \btShareReplay\% \\
    \bottomrule
  \end{tabular}
\end{table}

\paragraph{Subtask completion (\btShareComp\% of training mix).}
We convert native subtask segmentations from \nRobotSources{} robot datasets (AgiBot World Beta and 2026~\cite{agibotworld2025}, EBench~\cite{ebench}, Galaxea Open-World~\cite{galaxea2025}, InternData-A1~\cite{interndataa1}, RH20T~\cite{fang2024rh20t}, RoboCasa~\cite{nasiriany2024robocasa}, RoboDojo~\cite{robodojo}, and RoboTwin~2.0~\cite{chen2025robotwin2}) and two egocentric video datasets (Ego4D~\cite{grauman2022ego4d} and E10K~\cite{e10k}) into \textbf{\btUniqComp{} completion queries}.
For each annotated segment ($>1$\,s), we construct a matched pair: the segment's end frame provides the positive query and its midpoint provides the negative query.
Sampling the negative at the midpoint ensures that both queries share the same scene, objects, and instruction while differing primarily in whether the subtask has finished, whereas earlier frames often show pre-onset motion and late frames may already show the completed state.
LIBERO~\cite{liu2023libero} and RoboCerebra~\cite{robocerebra2025} are strictly held out from training to test unseen-source transfer.

\paragraph{Temporally localized execution anomalies (\btShareAnom\% of training mix).}
Public robot datasets rarely annotate when failures occur in time.
To close this gap, we combine public failed and successful policy rollouts from RoboDojo~\cite{robodojo} with \textbf{10{,}768 new training rollout videos} curated across two additional simulators using four open VLA policies: $\pi_{0.5}$~\cite{pi05}, X-VLA~\cite{zheng2025xvla}, and Fast-WAM~\cite{yuan2026fastwam} on RoboTwin~2.0~\cite{chen2025robotwin2}, and $\pi_0$~\cite{black2024pi0} and $\pi_{0.5}$ on RoboCasa~\cite{nasiriany2024robocasa}.
We use GPT-6.1 Terra~\cite{openai_gpt61terra} to annotate the start and end timestamps of each failure event in failed rollouts.
After filtering, this yields \textbf{50{,}817 retained failure events} across RoboDojo, RoboTwin~2.0, and RoboCasa, over $30\times$ the scale of RoboVAD~\cite{dura2026robovad} (1{,}570 events).

From the training events and matched successful rollouts, we construct \textbf{\btUniqAnom{} anomaly queries}, including \textbf{\btAnomNew{}} (8{,}887 positive--negative pairs) from our collected rollouts.
Each positive query is the 8-frame window ending at the annotated failure termination.
We draw negative windows from \emph{successful} policy rollouts rather than expert demonstrations (avoiding distribution shortcuts between demonstrations and policy rollouts; Appendix~\ref{supp:ablation}), matched by policy, task, and elapsed time on our collected rollouts, and by task, scene type, and policy where available on RoboDojo.

\paragraph{Blind human audit of failure labels.}
A blind human audit of 500 randomly sampled 8-frame windows across training and test splits confirmed \textbf{95.7\%} of training anomalies and \textbf{97.5\%} of test anomalies, with \textbf{94.3\%} overall agreement (Cohen's $\kappa = 0.81$) across the 474 clear windows (full breakdown in Appendix~\ref{supp:construction}).

\paragraph{General reasoning data (30.0\% of training mix).}
To prevent narrow fine-tuning from eroding general visual and physical reasoning and to provide transferable inductive biases for unseen robots, we mix in 15.0\% spatial reasoning data (RefSpatial~\cite{zhou2025roborefer}, SAT~\cite{ray2024sat}, VSI~\cite{yang2025cambrians}, SenseNova-SI~\cite{sensenovasi}, and VST~\cite{vst}), 10.0\% causal and physical reasoning data (CLEVRER~\cite{yi2020clevrer}, CoPhy~\cite{baradel2020cophy}, CRIPP~\cite{patel2022cripp}, CRAFT~\cite{ates2022craft}, and ContPhy~\cite{zheng2024contphy}), and 5.0\% text-only judgment distillation from the public JEV Distill Corpus~v3~\cite{sargedev2026jevdistill} (disjoint from all visual benchmarks), which supplies target probability distributions over answer options.

% ------------------------------------------------------------------
\subsection{Model Architecture and Training}
\label{sec:model}

\jev fine-tunes Qwen3.5-4B~\cite{qwen35} with LoRA adapters~\cite{hu2022lora}.
Adapting the single-pass option-logit fine-tuning recipe of open decision-model implementations~\cite{allebee2026jevk5,marosi2026decider,geuter2026releasinginnerjevsimple} to multi-frame embodied visual-language inputs, each query $q=(k, c, \phi_k(o_{1:t}))$ is formatted as a multiple-choice prompt with option letters $\mathcal{O} = \{\text{A}, \text{B}\}$ (generalizing naturally to multi-option reasoning benchmarks).
Rather than decoding free text, we read the vocabulary logits $z_o$ of the option-letter tokens at the answer position in a single forward pass and normalize them over $\mathcal{O}$:
\begin{equation}
  p_\theta(o \mid q) = \frac{\exp z_o}{\sum_{o' \in \mathcal{O}} \exp z_{o'}},
  \label{eq:readout}
\end{equation}
and minimize cross-entropy against the target distribution $y$:
\begin{equation}
  \mathcal{L}(\theta) = -\sum_{o \in \mathcal{O}} y_o \log p_\theta(o \mid q),
  \label{eq:loss}
\end{equation}
where $y$ is one-hot for all visual queries and a target probability distribution for text-only judgment distillation.
At inference time, \jev outputs the positive-option probability $p_t = p_\theta(o^+ \mid q)$ ($o^+ \in \mathcal{O}$) directly from one forward pass, eliminating autoregressive decoding and fragile text parsing.

We train the LoRA adapters for 12{,}000 steps with global batch size 256 across 32 GPUs, resizing input frames to a $256\times256$ pixel budget ($384\times384$ for spatial reasoning queries) and retaining all native camera views for completion queries.
Checkpoint step 12{,}000 achieves the highest validation score across evaluated checkpoints; full hyperparameters and prompt templates are detailed in Appendix~\ref{supp:impl}.

% ------------------------------------------------------------------
\subsection{Streaming Inference Acceleration}
\label{sec:accel}

To run visual-semantic monitoring continuously inside a control loop without blocking execution, we optimize both single-query compute and cross-query redundancy on a single A800 GPU ($256\times256$ per-frame pixel budget):
\begin{itemize}
  \item \textbf{Single-query acceleration (52.4\,ms / 19.08\,FPS, $4.0\times$ speedup):} We merge LoRA weights into the base parameters, replace linear-attention and convolution layers with fused FLA and Triton kernels, batch vision-encoder attention across same-sized frames, fuse linear projections and element-wise ops, and replay static CUDA Graphs across both the vision encoder and language model to eliminate kernel-launch overhead.
  \item \textbf{Streaming closed-loop acceleration (29.0\,ms / 34.5\,FPS, $7.3\times$ speedup):} In a rolling control loop, consecutive queries share most of their sliding-window frames and keep the same task/subtask text prompt. We cache visual embeddings for unchanged frames across ticks and precompute tokenized text and reusable KV states between requests.
\end{itemize}
Both accelerated variants preserve accuracy across the evaluation suite (Sec.~\ref{sec:exp-offline}, Appendix~\ref{supp:timing}).
At 1\,Hz checking, a single A800 GPU serves up to 32 concurrent single-camera robot streams.

%% file: sec/4_experiments.tex
\section{Experiments}
\label{sec:exp}

We evaluate \jev across five dimensions: (1)~offline accuracy, threshold robustness, general reasoning, and streaming speed across 17{,}498 in-distribution and out-of-distribution test questions (Sec.~\ref{sec:exp-offline}); (2)~data and model-capacity ablations (Sec.~\ref{sec:exp-ablation}); (3)~zero-shot real-robot anomaly detection on an ARX AC-One platform (Sec.~\ref{sec:exp-realrobot}); (4)~closed-loop agent deployment across Code-as-Policy recovery, real-time dynamic manipulation, and hierarchical VLA diagnostics (Sec.~\ref{sec:exp-agent}); and (5)~qualitative error analysis (Sec.~\ref{sec:exp-qual}).

% ------------------------------------------------------------------
\subsection{Experimental Setup}
\label{sec:exp-setup}

\begin{table}[t]
  \centering
  \caption{\textbf{Offline evaluation suite} (17{,}498 scored questions). \emph{Overlap} specifies training-data relation for \jev: \emph{new videos} and \emph{unseen tasks} come from sources represented in training (strictly disjoint by parent video or task); \emph{unseen source} supplies zero training examples. $^\ddagger$All seven reasoning benchmarks are unseen sources (VSI shares source-family images with VSI-590K; details in Appendix~\ref{supp:eval}).}
  \label{tab:evalsets}
  \footnotesize
  \setlength{\tabcolsep}{3pt}
  \begin{tabular}{@{}lrl@{}}
    \toprule
    Test set & Questions & Overlap \\
    \midrule
    \multicolumn{3}{@{}l}{\emph{Subtask completion}} \\
    \quad 11 training sources (9 robot + 2 ego.) & 4{,}878 & new videos (ID) \\
    \quad LIBERO + RoboCerebra (400 + 404) & \nUnseenSub & unseen source \\
    \multicolumn{3}{@{}l}{\emph{Execution anomaly}} \\
    \quad WFB, RoboTwin seen tasks & \wfbRtSeenN & new videos (ID) \\
    \quad RoboDojo (4 held-out tasks) & 600 & unseen tasks \\
    \quad WFB, RoboTwin unseen tasks & \wfbRtUnseenN & unseen tasks \\
    \quad WFB, LIBERO & 919 & unseen source \\
    \multicolumn{3}{@{}l}{\emph{Spatial and causal reasoning}} \\
    \quad 7 public benchmarks & 9{,}442 & unseen source$^\ddagger$ \\
    \bottomrule
  \end{tabular}
\end{table}

\paragraph{Test suite.}
We evaluate on \textbf{17{,}498 scored test questions} completely disjoint from training (Tab.~\ref{tab:evalsets}).
Splits containing held-out videos from training sources measure \emph{in-distribution} (ID) performance; splits containing held-out tasks (RoboDojo, WFB RoboTwin unseen) or entirely unseen datasets and robots (LIBERO~\cite{liu2023libero}, RoboCerebra~\cite{robocerebra2025}, WFB LIBERO~\cite{zhang2026worldfailbench}) measure \emph{out-of-distribution} (OOD) generalization.
Seven public spatial and causal benchmarks (9{,}442 questions; CV-Bench~\cite{tong2024cambrian1}, RoboSpatial-Home~\cite{song2025robospatial}, VSI-Bench~\cite{yang2025thinking}, CausalSpatial~\cite{ma2026causalspatial}, MMSI-Bench~\cite{yang2026mmsi}, CausalVidQA~\cite{li2022causalvidqa}, and ERQA~\cite{gemini2025robotics}) verify that fine-tuning does not degrade general reasoning.

\paragraph{Baselines.}
We compare \jev against its base model Qwen3.5-4B~\cite{qwen35} and six strong baselines spanning frontier decision APIs, large open VLMs, compact decision models, and specialized robot reward models:
TypeSafe Jev~1.14~\cite{almeida2026jev} (closed-source API), Gemini Decision~\cite{google2026decisions} (closed-source API), JEV-27B-VL~\cite{autotrust2026jev27bvl}, Qwen3.8-27B~\cite{qwen38}, Valen-4B~\cite{valen2026}, and Robometer~\cite{liang2026robometer}.
All VLM and decision-model baselines receive identical frames, prompts, and answer options under their native image-resolution interfaces (Appendix~\ref{supp:baselines}).
Because Robometer~\cite{liang2026robometer} is a specialized reward model rather than a multiple-choice VLM, we evaluate it under its native interfaces: its per-frame success head ($\ge 0.5$) over the full subtask history from segment start to $t$ for completion (0.76\,s/call; LIBERO is in-distribution for Robometer), and its own paper's progress-trend rule over our 8-frame window for anomalies (Pearson $r < -0.5$ over its default five-value window, i.e., $s > 0.75$; 0.22\,s/call).

\paragraph{Metrics.}
We report pooled balanced accuracy (BA) at the default threshold (0.5) and threshold-free AUROC per test set, along with 95\% confidence intervals from paired parent-video bootstrap resampling (10{,}000 resamples for ablations and 1{,}000 for ROC bands; Appendix~\ref{supp:eval}).

% ------------------------------------------------------------------
\subsection{Offline Generalization and Speed}
\label{sec:exp-offline}

\begin{table}[t]
  \centering
  \caption{\textbf{In-distribution accuracy, general reasoning, and latency.} BA (\%) and AUROC (\%) on held-out videos of training sources, macro accuracy over 7 spatial/causal benchmarks (9{,}442 questions), and mean latency (s/call). Bold: best per column; blue: \jev's gain over Qwen3.5-4B. $^\dagger$Closed-source API. $^\S$Robometer uses its native full-subtask success head for completion (0.76\,s/call) and progress-trend rule for anomalies (0.22\,s/call). $^*$Accelerated \jev at the $256\times256$ training budget on one A800, as two rows: a standalone query per check, and a closed-loop stream with two new frames per check (vs.\ 0.21\,s unaccelerated PyTorch at the same budget).}
  \label{tab:main}
  \scriptsize
  \setlength{\tabcolsep}{2.2pt}
  \resizebox{\columnwidth}{!}{\begin{tabular}{@{}l *{4}{c} c c@{}}
    \toprule
    & \multicolumn{2}{c}{Subtask (ID)} & \multicolumn{2}{c}{WFB-RT (ID)} & Spat./ & Lat. \\
    \cmidrule(lr){2-3}\cmidrule(lr){4-5}
    Model & BA & AUC & BA & AUC & Caus. & s/call \\
    \midrule
    TypeSafe Jev 1.14$^\dagger$~\cite{almeida2026jev} & 60.2 & 64.2 & 75.2 & 83.7 & \textbf{65.9} & 0.68 \\
    Gemini Decision$^\dagger$~\cite{google2026decisions} & 58.3 & 62.8 & 63.0 & 85.3 & 62.7 & 3.20 \\
    JEV-27B-VL~\cite{autotrust2026jev27bvl} & 58.4 & 62.1 & 67.3 & 79.4 & 63.8 & 1.02 \\
    Qwen3.8-27B~\cite{qwen38} & 58.6 & 63.1 & 61.0 & 70.1 & 61.4 & 1.04 \\
    Valen-4B~\cite{valen2026} & 55.9 & 59.5 & 53.2 & 69.0 & 59.8 & 0.60 \\
    Robometer$^\S$~\cite{liang2026robometer} & 56.3 & 63.0 & 66.7 & 78.8 & -- & 0.22 \\
    \midrule
    Qwen3.5-4B (base) & 54.4 & 55.3 & 49.8 & 59.0 & 55.9 & 0.33 \\
    \jev (4B) & \textbf{86.4}\dl{32.0} & 93.5\dl{38.2} & \textbf{82.3}\dl{32.5} & 90.4\dl{31.4} & 60.0\dl{4.1} & 0.33 \\
    \jev$^*$ (standalone) & 86.2 & \textbf{93.6} & 80.6 & \textbf{90.6} & 59.4 & 0.052 \\
    \jev$^*$ (streaming) & 86.2 & 93.5 & 81.2 & \textbf{90.6} & 59.3 & \textbf{0.029} \\
    \bottomrule
  \end{tabular}}
\end{table}

\begin{table*}[t]
  \centering
  \caption{\textbf{Out-of-distribution generalization across unseen tasks and unseen robot sources} (\%). Metrics, bold, blue gains, $^\dagger$, $^\S$, and $^*$ follow Tab.~\ref{tab:main}. $^\ddagger$LIBERO is in-distribution for Robometer~\cite{liang2026robometer}, yet \jev outperforms it zero-shot on both LIBERO completion and WFB-LIBERO anomalies. Under our short 4-frame online window, Robometer's completion accuracy drops to near chance ($\approx$50\%).}
  \label{tab:ood}
  \footnotesize
  \setlength{\tabcolsep}{3.2pt}
  \begin{tabular}{@{}l *{10}{w{c}{3.7em}}@{}}
    \toprule
    & \multicolumn{4}{c}{Subtask Completion (Unseen Sources)} & \multicolumn{6}{c}{Execution Anomaly (Unseen Tasks \& Unseen Source)} \\
    \cmidrule(lr){2-5}\cmidrule(lr){6-11}
    & \multicolumn{2}{c}{LIBERO} & \multicolumn{2}{c}{RoboCerebra} & \multicolumn{2}{c}{RoboDojo (uns.)} & \multicolumn{2}{c}{WFB-RT (uns.)} & \multicolumn{2}{c}{WFB-LIBERO} \\
    \cmidrule(lr){2-3}\cmidrule(lr){4-5}\cmidrule(lr){6-7}\cmidrule(lr){8-9}\cmidrule(lr){10-11}
    Model & BA & AUC & BA & AUC & BA & AUC & BA & AUC & BA & AUC \\
    \midrule
    TypeSafe Jev 1.14$^\dagger$~\cite{almeida2026jev} & 82.0 & 91.5 & 73.3 & 83.4 & 67.2 & 74.6 & 88.0 & 93.1 & 79.5 & 88.3 \\
    Gemini Decision$^\dagger$~\cite{google2026decisions} & 73.0 & 86.0 & 68.3 & 77.3 & 52.0 & 56.3 & 57.1 & 71.6 & 69.1 & 78.3 \\
    JEV-27B-VL~\cite{autotrust2026jev27bvl} & 83.0 & 92.6 & 73.8 & 82.6 & 61.7 & 75.2 & 69.6 & 90.1 & 69.1 & 79.0 \\
    Qwen3.8-27B~\cite{qwen38} & 84.0 & 93.5 & 68.1 & 77.7 & 55.2 & 59.6 & 62.3 & 80.9 & 68.8 & 70.9 \\
    Valen-4B~\cite{valen2026} & 72.8 & 79.3 & 67.1 & 75.4 & 52.3 & 72.7 & 50.0 & 63.3 & 58.5 & 74.2 \\
    Robometer$^\S$~\cite{liang2026robometer} & 86.0$^\ddagger$ & 92.4$^\ddagger$ & 70.1 & 78.4 & 61.5 & 72.9 & 80.4 & 85.5 & 65.6$^\ddagger$ & 76.0$^\ddagger$ \\
    \midrule
    Qwen3.5-4B (base) & 65.8 & 74.1 & 56.2 & 60.6 & 49.8 & 54.6 & 47.3 & 55.4 & 58.7 & 63.3 \\
    \jev (4B) & \textbf{95.8}\dl{30.0} & \textbf{99.4}\dl{25.3} & \textbf{79.7}\dl{23.5} & \textbf{88.5}\dl{27.9} & \textbf{79.2}\dl{29.4} & \textbf{88.3}\dl{33.7} & 89.0\dl{41.7} & 92.1\dl{36.7} & 84.3\dl{25.6} & \textbf{92.2}\dl{28.9} \\
    \jev$^*$ (standalone) & 95.3 & 99.3 & 71.5 & 80.9 & 76.5 & 86.4 & \textbf{94.1} & \textbf{94.7} & \textbf{84.4} & 92.1 \\
    \jev$^*$ (streaming) & 95.0 & 99.3 & 71.5 & 80.9 & 76.8 & 86.4 & 93.4 & \textbf{94.7} & \textbf{84.4} & 92.1 \\
    \bottomrule
  \end{tabular}
\end{table*}

\begin{figure*}[t]
  \centering
  \includegraphics[width=0.88\linewidth]{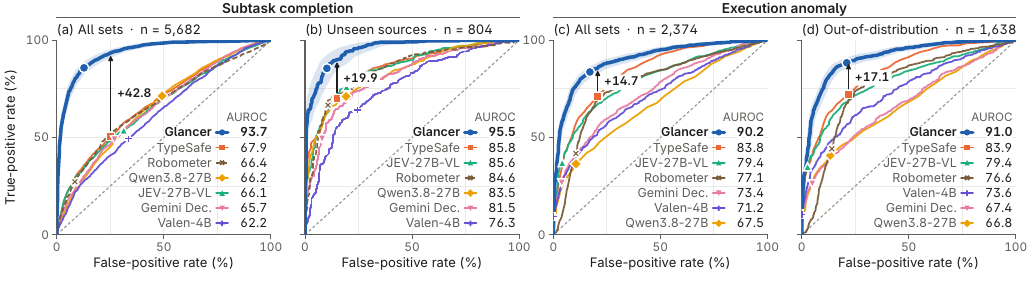}
  \caption{\textbf{ROC curves across operating thresholds.} (a,~b)~Subtask completion (all 5{,}682 questions / 804 unseen-source questions); (c,~d)~Execution anomaly (all 2{,}374 questions / 1{,}638 OOD questions). Dots mark default operating points; arrows annotate \jev's TPR gain at TypeSafe Jev~1.14's FPR; shaded bands show 95\% video-level bootstrap CIs. On (a,~b), Robometer (dashed) applies its success head to the full subtask history, unlike the other models' 4-frame window.}
  \label{fig:roc}
\end{figure*}

\paragraph{In-distribution accuracy (Tab.~\ref{tab:main}).}
On held-out videos of the 11 completion sources, Qwen3.5-4B performs near chance (54.4\% BA, 55.3\% AUROC) and marks 52.6\% of unfinished subtasks as complete.
Existing baselines (27B open VLMs, commercial decision APIs, and Robometer) reach at most 60.2\% BA.
\jev raises its 4B base model by +32.0 points to \textbf{86.4\% BA} (93.5\% AUROC) and cuts premature completions to \textbf{13.2\%}.
On in-distribution execution anomalies (WFB-RT seen), \jev similarly lifts BA from 49.8\% to \textbf{82.3\%} (90.4\% AUROC), outperforming every baseline in both metrics.

\paragraph{Out-of-distribution generalization (Tab.~\ref{tab:ood}, Fig.~\ref{fig:roc}).}
These gains are not mere format adaptation: \jev leads all six baselines on nearly every unseen robot, simulator, and task.
On unseen completion sources, \jev reaches \textbf{87.8\% BA} overall (\textbf{95.8\%} BA / 99.4\% AUROC on LIBERO; \textbf{79.7\%} BA / 88.5\% AUROC on RoboCerebra).
On OOD execution anomalies, \jev reaches \textbf{84.2\% BA} overall, leading every baseline on unseen RoboDojo tasks (\textbf{79.2\%} BA / 88.3\% AUROC) and the unseen WFB-LIBERO source (\textbf{84.3\%} BA / 92.2\% AUROC), while matching or exceeding TypeSafe Jev~1.14 on the 119-question WFB-RT unseen split (89.0\% BA unaccelerated, \textbf{94.1\%} accelerated).
\jev beats Robometer on every benchmark even when Robometer is granted full subtask histories and despite LIBERO appearing in Robometer's training data; when restricted to our short 4-frame online window, Robometer's completion accuracy collapses to near chance ($\approx$50\%).
Across operating thresholds (Fig.~\ref{fig:roc}), \jev's ROC curves lie strictly above all baselines across nearly the entire false-positive spectrum, gaining \textbf{+19.9 TPR points} on unseen-source completion and \textbf{+17.1 TPR points} on OOD anomalies at TypeSafe Jev~1.14's false-positive rate.

\paragraph{General reasoning.}
Across the seven spatial and causal reasoning benchmarks, \jev improves over Qwen3.5-4B from \textbf{55.9\% to 60.0\%} (+4.1 points, Tab.~\ref{tab:main}), confirming that fine-tuning improves average general reasoning across the seven benchmarks.
Larger and frontier baselines (TypeSafe Jev~1.14 at 65.9\%, JEV-27B-VL at 63.8\%, Gemini Decision at 62.7\%, and Qwen3.8-27B at 61.4\%) remain slightly higher on these general benchmarks, reflecting their greater parameter count.

\paragraph{Streaming speed and visual token budget.}
Even unaccelerated, \jev (0.33\,s/call) runs $3\times$ faster than local 27B models (1.02--1.04\,s/call).
With streaming acceleration at our $256\times256$ training budget, latency drops to \textbf{52.4\,ms} for a standalone query and \textbf{29.0\,ms} per check in a closed-loop stream ($23\times$--$110\times$ faster than commercial APIs).
The two accelerated rows differ by at most 0.7 points on any test set, so streaming costs no accuracy over a standalone query.
Both accelerated rows run at the $256\times256$ training resolution ($384\times384$ for spatial queries), whereas the main \jev row uses the full evaluation resolution (Appendix~\ref{supp:protocol}).
At the same resolution, acceleration changes BA by at most 1.7 points (Appendix~\ref{supp:timing}); the lower resolution itself costs at most 3.4 BA points on the other test sets but 8.4 points on RoboCerebra.
Upsampling the $256\times256$ RoboCerebra frames back to $512\times512$ restores their 256-token visual budget without adding pixel detail and recovers \textbf{78.2\% BA} (vs.\ 79.7\% original; Appendix~\ref{supp:protocol}), indicating that visual token budget accounts for most of the gap.

% ------------------------------------------------------------------
\subsection{Ablation Study}
\label{sec:exp-ablation}

\begin{table*}[t]
  \centering
  \caption{\textbf{Data and capacity ablations} ($\Delta$ BA in points relative to \jev; negative values are drops; $^*$paired 95\% bootstrap CI excludes zero). Each variant removes one data component or replaces Qwen3.5-4B with Qwen3.5-2B under the same 12{,}000-step schedule. Full AUROC and CIs appear in Appendix~\ref{supp:ablation}.}
  \label{tab:ablation}
  \small
  \setlength{\tabcolsep}{5pt}
  \begin{tabular}{@{}l ccc ccc c@{}}
    \toprule
    & \multicolumn{3}{c}{Training sources} & \multicolumn{3}{c}{Unseen sources} & \\
    \cmidrule(lr){2-4}\cmidrule(lr){5-7}
    Variant & Subtask & RoboDojo & WFB-RT & LIBERO & RoboCerebra & WFB-LIBERO & Spat./caus. \\
    \midrule
    (a) $-$ subtask data        & $-$31.8$^*$ & $-$0.2 & $+$0.9 & $-$18.3$^*$ & $-$10.9$^*$ & $+$2.0 & $-$0.7 \\
    (b) $-$ anomaly data        & $-$0.2 & $-$28.0$^*$ & $-$30.2$^*$ & $-$0.8 & $-$2.5 & $-$23.1$^*$ & $-$0.5 \\
    (c) $-$ our failure rollouts & $-$0.0 & $+$3.0$^*$ & $-$11.3$^*$ & $-$2.0 & $-$0.7 & $-$2.6$^*$ & $-$0.7$^*$ \\
    (d) $-$ egocentric data     & $-$5.4$^*$ & $-$1.5 & $+$0.7 & $-$1.0 & $-$6.4$^*$ & $-$2.0 & $-$0.2 \\
    (e) $-$ spatial/causal data & $-$0.2 & $+$0.8 & $+$1.5 & $-$2.8$^*$ & $-$4.0$^*$ & $-$8.5$^*$ & $-$2.4$^*$ \\
    (f) 2B backbone             & $-$3.3$^*$ & $-$5.3$^*$ & $-$8.9$^*$ & $-$5.3$^*$ & $-$11.1$^*$ & $-$6.4$^*$ & $-$4.9$^*$ \\
    \bottomrule
  \end{tabular}
\end{table*}

We conduct one-component-out ablations keeping optimizer, seed, and 12{,}000-step budget fixed (Tab.~\ref{tab:ablation}), revealing four findings:
\begin{enumerate}
  \item \textbf{Minimal task interference (rows a--b):} Removing subtask data collapses subtask BA by 31.8 points while changing anomaly BA by at most 2.0 points; removing anomaly data collapses anomaly BA by 23.1--30.2 points while leaving ID subtask BA virtually unchanged ($-$0.2). Unifying both checks in one 4B model incurs minimal BA trade-off.
  \item \textbf{Collected VLA failure rollouts prevent single-simulator overfitting (row c):} Dropping our 10{,}768 collected training videos leaves only RoboDojo anomalies, slightly boosting RoboDojo BA (+3.0) via oversampling while sharply hurting WFB-RT ($-$11.3) and unseen WFB-LIBERO ($-$2.6). Because anomalies represent only 2.4\% of the training mix, scaling failure diversity across simulators directly improves cross-domain transfer.
  \item \textbf{Auxiliary data diversity drives OOD transfer (rows d--e):} Removing spatial and causal data has negligible effect on training sources ($-$0.2 to +1.5), yet significantly degrades every unseen source: LIBERO ($-$2.8), RoboCerebra ($-$4.0), and WFB-LIBERO ($-$8.5). Similarly, removing egocentric data slightly raises ID robot completion (+1.1 on robot sources alone; Appendix~\ref{supp:ablation}) while dropping unseen RoboCerebra by $-$6.4 points. The value of diverse auxiliary supervision is thus revealed primarily out of distribution.
  \item \textbf{Model capacity matters everywhere (row f):} Replacing Qwen3.5-4B with Qwen3.5-2B degrades every benchmark, most sharply on unseen RoboCerebra ($-$11.1) and on WFB-RT ($-$8.9).
\end{enumerate}

% ------------------------------------------------------------------
\subsection{Zero-Shot Real-Robot Anomaly Detection}
\label{sec:exp-realrobot}

\begin{figure}[t]
  \centering
  \includegraphics[width=0.96\linewidth]{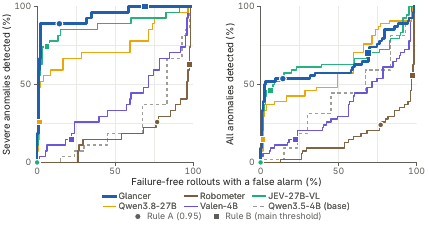}
  \caption{\textbf{Zero-shot real-robot detection vs.\ false-alarm tradeoff (ARX AC-One).} Threshold sweep over 173 head-camera rollouts (47 failed with 27 severe / 54 total failures; 126 failure-free) under a two-consecutive-check alarm rule and 2\,s detection window. Circles: Rule~A (0.95); squares: Rule~B (0.5 VLMs, $s{>}0.75$ Robometer).}
  \label{fig:realrobot-curve}
\end{figure}

\begin{table}[t]
  \centering
  \caption{\textbf{Zero-shot real-robot anomaly detection on ARX AC-One} (173 rollouts: 47 failed with 27 severe / 54 total events; 126 failure-free). Alarms require two consecutive checks above threshold and count if triggered within 2\,s. Rule~A: strict 0.95 threshold; Rule~B: default evaluation threshold (0.5 VLMs; $s{>}0.75$ Robometer).}
  \label{tab:realrobot}
  \scriptsize
  \setlength{\tabcolsep}{2.5pt}
  \resizebox{\columnwidth}{!}{\begin{tabular}{@{}llcccc@{}}
    \toprule
    Model & Rule & Severe (/27) & All (/54) & Pre-fail & FA (/126) \\
    \midrule
    Qwen3.5-4B (base) & A / B & 0 / 0 & 0 / 0 & 0 / 0 & 0.0\% / 0.0\% \\
    JEV-27B-VL & A / B & 0 / 20 & 0 / 25 & 0 / 8 & 0.0\% / 6.3\% \\
    Qwen3.8-27B & A / B & 0 / 7 & 0 / 8 & 0 / 0 & 0.0\% / 1.6\% \\
    Valen-4B & A / B & 0 / 4 & 0 / 8 & 0 / 7 & 0.0\% / 22.2\% \\
    Robometer & A / B & 7 / 17 & 13 / 30 & 87 / 298 & 77.0\% / 97.6\% \\
    \midrule
    \jev (ours) & A & 24 & 29 & 1 & 14.3\% (18) \\
    \jev (ours) & B & \textbf{27} & \textbf{38} & 34 & 69.0\% (87) \\
    \bottomrule
  \end{tabular}}
\end{table}

\begin{figure*}[t]
  \centering
  \includegraphics[width=0.72\linewidth]{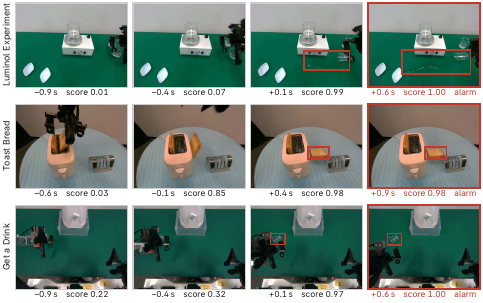}
  \caption{\textbf{Severe real-robot failures flagged zero-shot by \jev (Rule~A, threshold 0.95).} Head-camera checks spaced 0.5\,s apart on an ARX AC-One robot across three unseen real-world tasks: \emph{Luminol Experiment} (beaker drop and liquid spill), \emph{Toast Bread} (slice falls out of toaster), and \emph{Get a Drink} (cup slips from gripper). Red highlights the second consecutive check above 0.95.}
  \label{fig:realrobot}
\end{figure*}

To test sim-to-real transfer without any real-robot anomaly fine-tuning, we evaluate all local models zero-shot on \textbf{173 head-camera rollouts} ($640\times480$, checked every 0.5\,s with 8-frame / 0.25\,s windows) collected from learned policies on a physical ARX AC-One robot across three unseen real-world tasks: \emph{Luminol Experiment} (83 rollouts), \emph{Toast Bread} (55), and \emph{Get a Drink} (35).
Human annotation marks 54 failure events across 47 failed rollouts (27 clear \emph{severe} failures such as spills, drops, and slips, and 27 minor or ambiguous deviations), leaving 126 failure-free rollouts.
To suppress single-frame jitter, an alarm fires only after two consecutive checks exceed the threshold and counts as a detection if active within 2\,s of the annotated failure.

Across the full threshold sweep (Fig.~\ref{fig:realrobot-curve}), \jev dominates every baseline on severe failures: at 24/27 severe-failure recall, \jev triggers false alarms on only \textbf{3/126 (2.4\%)} failure-free rollouts, compared with \textbf{49/126 (38.9\%)} for the strongest baseline (JEV-27B-VL), over \textbf{$16\times$ fewer false alarms}.
At fixed operating points (Tab.~\ref{tab:realrobot}), strict Rule~A (threshold 0.95) still catches \textbf{24/27} severe failures with just 1 pre-failure alarm and 14.3\% (18/126) false-alarm rollouts (Fig.~\ref{fig:realrobot}), whereas all other VLM baselines detect \textbf{0/27} and Robometer detects only 7/27 at a 77.0\% false-alarm rate.
At default Rule~B (0.5), \jev recovers all \textbf{27/27} severe failures (38/54 total).
On the same sweep, the un-finetuned Qwen3.5-4B base model requires \textbf{97.6\% (123/126)} false-alarm rollouts to reach 24/27 severe recall (vs.\ \textbf{2.4\%} for \jev), confirming that zero-shot real-world discriminative transfer comes from our fine-tuning.

% ------------------------------------------------------------------
\subsection{Closed-Loop Agent Deployment}
\label{sec:exp-agent}

We deploy the same \jev checkpoint across three closed-loop agent settings covering failure recovery, real-time dynamic timing, and hierarchical VLA gating.

\subsubsection{Anomaly Recovery in Code-as-Policy \mbox{(CaP-X)}}

\begin{table}[t]
  \centering
  \caption{\textbf{Closed-loop anomaly recovery in CaP-X} (successful episodes / 100 on unseen Robosuite tasks; Wilson 95\% CIs in Appendix~\ref{supp:capx}). Every simulated second, the monitor inspects the last 1.75\,s (8 frames); on an alarm, GPT-6 Astra pauses execution and optionally synthesizes a replacement program (up to 5 replans).}
  \label{tab:capx}
  \footnotesize
  \setlength{\tabcolsep}{2.8pt}
  \begin{tabular}{@{}lcccc@{}}
    \toprule
    & \multicolumn{2}{c}{Stack} & \multicolumn{2}{c}{Restack} \\
    \cmidrule(lr){2-3}\cmidrule(lr){4-5}
    Online Judge & Succ. & \shortstack{Alarmed ep.\\/ Replans} & Succ. & \shortstack{Alarmed ep.\\/ Replans} \\
    \midrule
    None (open-loop) & 75 & 0 / 0 & 0 & 0 / 0 \\
    Valen-4B (0.5) & 73 & 11 / 3 & 7 & 17 / 14 \\
    Valen-4B (0.8) & 67 & -- & 0 & -- \\
    \jev (0.8) & \textbf{86} & 23 / 31 & \textbf{22} & 38 / 46 \\
    \bottomrule
  \end{tabular}
\end{table}

We integrate \jev into CaP-X~\cite{fu2026capx}, where GPT-6 Astra~\cite{openai_gpt6astra} synthesizes Python manipulation programs calling perception and motion APIs on two unseen Robosuite~\cite{zhu2020robosuite} tasks: \emph{Stack} (stack red cube on green cube) and \emph{Restack} (reverse-stack when green initially rests on red).
Every simulated second, an online monitor checks the last 1.75\,s (8 frames); on an alarm, execution pauses and Astra inspects the flagged frames and active code to either resume or write a replacement program from the current state (at most 5 replacements, 100 episodes/arm).

As shown in Tab.~\ref{tab:capx}, \jev (fixed threshold 0.8) lifts success from 75 to \textbf{86/100} on Stack (+11 points) and from 0 to \textbf{22/100} on Restack (+22 points), achieving over $3\times$ Valen-4B's recovery on Restack (7/100 at its stronger 0.5 threshold).
Score-distribution analysis explains this gap (Appendix~\ref{supp:capx}): Valen-4B's anomaly probabilities are severely compressed toward zero (RoboDojo median 0.23 anomalous vs.\ 0.16 normal, compared with 0.96 vs.\ 0.25 for \jev), so raising Valen-4B to 0.8 collapses its performance to 67/100 Stack and 0/100 Restack.
\jev raises an alarm in 38 Restack episodes (46 replans), versus 17 for Valen-4B, and all 22 successful \jev Restack episodes occur among those 38 alarmed episodes.

\subsubsection{Real-Time Dynamic Manipulation (RoboDyna LoadTrain)}

\begin{table}[t]
  \centering
  \caption{\textbf{Real-time subtask checking on RoboDyna LoadTrain} (50 unseen test seeds; 250\,Hz real-time physics, 10\,Hz camera, 1-lap limit). Thresholds are calibrated on 30 validation seeds ($<1\%$ negative budget). \jev and Qwen/JEV baselines run via vLLM; Valen-4B and Robometer use official implementations. $^*$Both 3\,s and 5\,s frontier API checking intervals score 0/50.}
  \label{tab:loadtrain}
  \scriptsize
  \setlength{\tabcolsep}{3pt}
  \resizebox{\columnwidth}{!}{\begin{tabular}{@{}lccc@{}}
    \toprule
    Online Judge & Success (/50) & Early / Late & p50 Lat.\ (ms) \\
    \midrule
    Oracle (ground-truth trigger) & 50 (100\%) & 0 / 0 & -- \\
    Open-loop fixed timer & 37 (74\%) & 8 / 5 & -- \\
    GPT-6 Astra (3\,s / 5\,s)$^*$ & 0 (0\%) & 0 / 50 & 6230 / 5792 \\
    Qwen3.8-27B~\cite{qwen38} & 15 (30\%) & 0 / 35 & 150 \\
    Robometer~\cite{liang2026robometer} & 22 (44\%) & 4 / 24 & 121 \\
    JEV-27B-VL~\cite{autotrust2026jev27bvl} & 23 (46\%) & 0 / 27 & 227 \\
    Qwen3.5-4B (base) & 26 (52\%) & 7 / 17 & 67 \\
    Valen-4B~\cite{valen2026} & 38 (76\%) & 0 / 12 & 258 \\
    \midrule
    \jev (ours, 10\,Hz, $k{=}2$) & \textbf{41 (82\%)} & 3 / 6 & \textbf{67} \\
    \emph{\jev @ 5 / 2 / 1\,Hz ($k{=}2$)} & \emph{36 / 21 / 6} & -- & \emph{67} \\
    \emph{\jev @ 10 / 5 / 2 / 1\,Hz ($k{=}1$)} & \emph{40 / 39 / 32 / 25} & -- & \emph{67} \\
    \bottomrule
  \end{tabular}}
\end{table}

Next, we test zero-shot closed-loop timing where execution runs continuously in real time without pausing: the unseen RoboDyna~\cite{robodyna2026} \emph{LoadTrain} benchmark.
Under continuous 250\,Hz real-time physics and a 10\,Hz camera, a UR5 robot holds a yellow marble above a moving toy train and must release it precisely as the red wagon passes underneath within a single lap.
Because latency directly translates into spatial lag, slow checks systematically drop the marble behind the wagon.

In Tab.~\ref{tab:loadtrain}, \jev achieves the highest success rate at \textbf{41/50 (82\%)} with only 67\,ms p50 vLLM latency, outperforming an open-loop fixed timer (37/50), Valen-4B (38/50 at nearly $4\times$ higher latency, 258\,ms), all other local models (15--26/50), and periodic GPT-6 Astra checking (\textbf{0/50}, as $\sim$6\,s API latency causes all 50 drops to arrive late).
Holding \jev's model weights and latency fixed while lowering its check frequency from 10\,Hz to 1\,Hz drops success sharply from \textbf{82\% to 12\%} ($k{=}2$ consecutive confirmations) and monotonically from \textbf{80\% to 50\%} even at $k{=}1$.
This provides direct causal evidence that high-frequency, low-latency visual monitoring is essential for dynamic closed-loop manipulation.

\begin{figure*}[t]
  \centering
  \setlength{\tabcolsep}{2pt}
  \begin{tabular}{@{}p{0.495\textwidth}p{0.495\textwidth}@{}}
    \includegraphics[width=\linewidth]{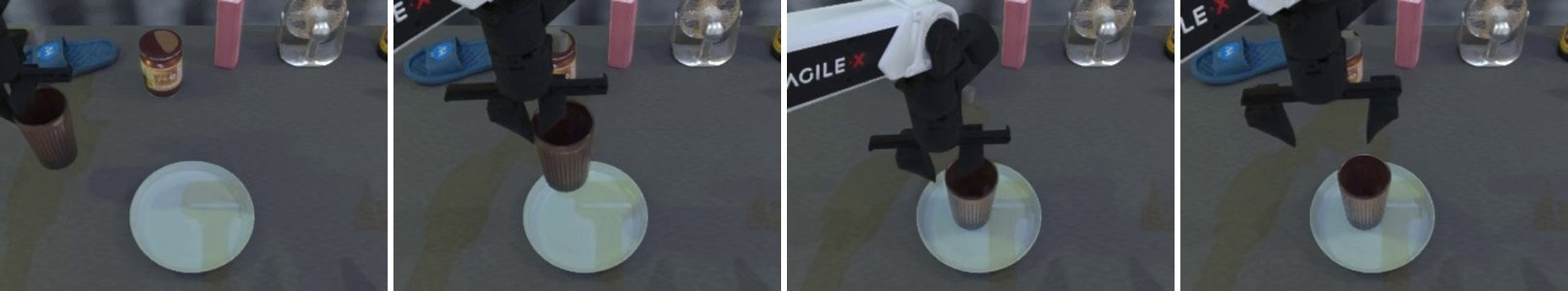} &
    \includegraphics[width=\linewidth]{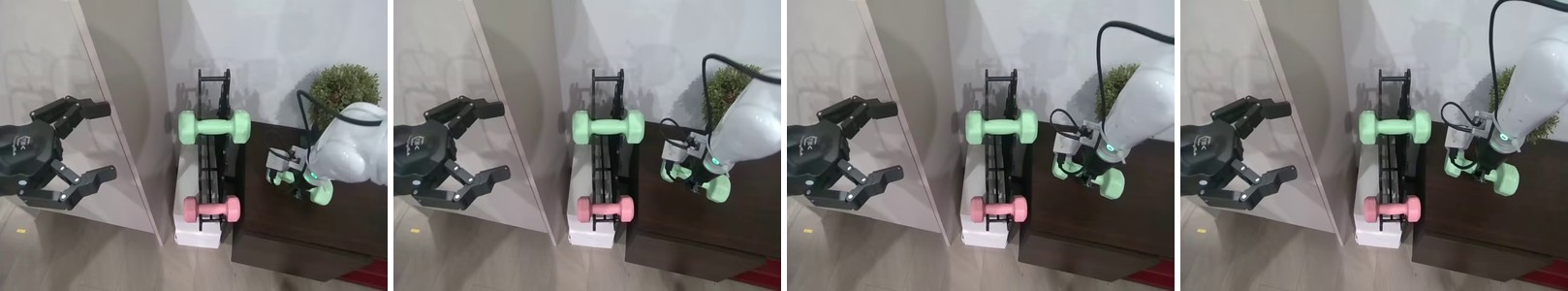} \\
    \footnotesize\textbf{(a) Subtask, correct.} ``Places the drinking cup onto the ceramic plate.'' At segment end (shown), $p{>}0.99$; 0.9\,s earlier while held above the plate, $p{<}0.01$. &
    \footnotesize\textbf{(b) Subtask, premature.} ``Lift the held green dumbbell with right arm.'' The dumbbell is grasped and partly raised ($p{=}0.65$), 2.4\,s before the annotated segment ends. \\[3pt]
    \includegraphics[width=\linewidth]{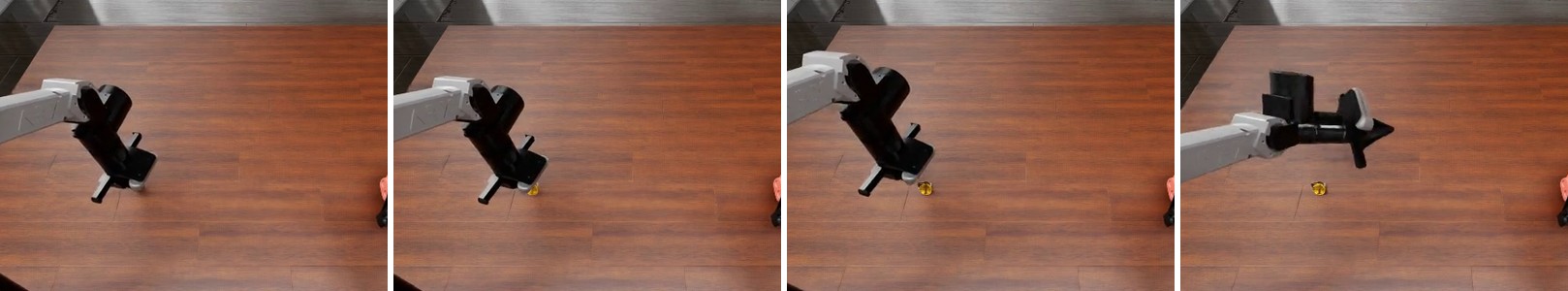} &
    \includegraphics[width=\linewidth]{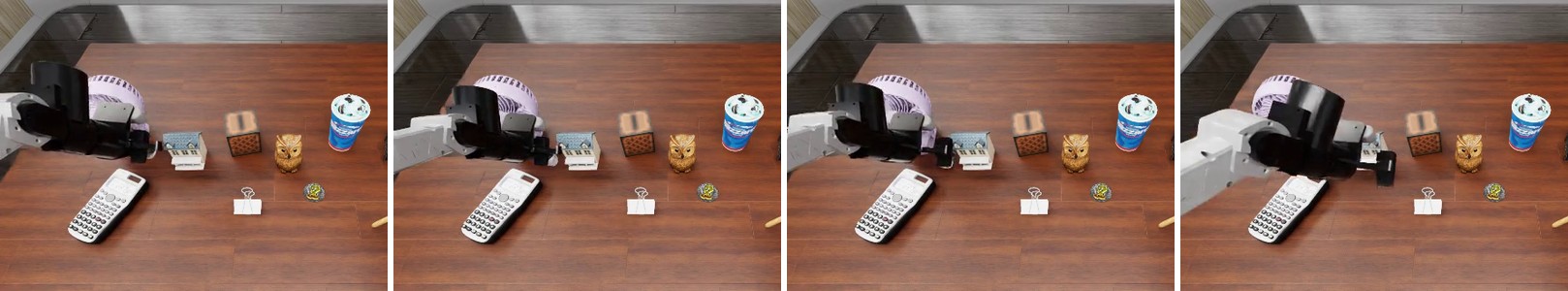} \\
    \footnotesize\textbf{(c) Anomaly, detected.} Unseen task \emph{deposit coin}: the gripper closes beside the coin and lifts empty (missed grasp), $p{=}0.99$. &
    \footnotesize\textbf{(d) Anomaly, false alarm.} Unseen task \emph{general pickup}, successful rollout: the gripper hovers and re-approaches before lifting ($p{=}0.97$), labeled normal. \\
  \end{tabular}
  \caption{\textbf{Qualitative test-set judgments.} Each strip shows frames at $-1.5$, $-1.0$, $-0.5$, and $0$\,s relative to query time $t$; $p$ denotes \jev's predicted positive probability. (a)~RoboTwin~2.0 (top view shown; model sees all 3 views); (b)~AgiBot World (head view shown; model sees all 3 views); (c,~d)~RoboDojo unseen tasks (4 of 8 frames shown).}
  \label{fig:qual}
\end{figure*}

\subsubsection{Hierarchical VLA Gating on LIBERO-10}

Finally, we evaluate subtask-completion gating in a hierarchical VLA agent pairing a $\pi_{0.5}$ policy with a Qwen3.8-27B brain across 8 LIBERO-10 tasks (100 episodes/arm, simulator-success termination with wrist-view and proprioceptive brain context; Appendix~\ref{supp:agentA}).
\jev matches task success (\textbf{90\%} vs.\ 89--93\% for periodic brain checking) and cuts \textbf{8.8 brain calls} and \textbf{106\,s} of wall-clock time per episode relative to 1\,s periodic checking, while matching 3\,s and 5\,s checking in success (90\% vs.\ 89\% and 91\%) because $\pi_{0.5}$ completes LIBERO-10 tasks in nearly identical step counts (283--290 steps) regardless of subgoal update frequency, suggesting that the policy relies little on timely subgoal switches on these tasks.
Together with CaP-X and LoadTrain, these results clarify where fast visual monitoring delivers the largest closed-loop gains: dynamic timing and failure recovery.

% ------------------------------------------------------------------
\subsection{Qualitative Examples and Error Analysis}
\label{sec:exp-qual}

Fig.~\ref{fig:qual} illustrates representative predictions and failure modes on held-out test episodes.
On subtask completion, \jev cleanly separates completed states from ongoing actions (Fig.~\ref{fig:qual}a, $p{>}0.99$ at placement vs.\ $p{<}0.01$ 0.9\,s earlier); remaining errors occur mainly right before completion (such as grasping and partially lifting an object before the annotated segment ends, Fig.~\ref{fig:qual}b, $p{=}0.65$) or under tiny visual changes and occluded contact.
Probing 805 test subtasks along normalized progress $t \in [0.1, 1.0]$ (Appendix~\ref{supp:progress}) confirms that predicted completion probability stays low through $t{=}0.5$ and rises sharply near the segment end.
On execution anomalies, \jev reliably catches clear failures such as missed grasps on unseen tasks (Fig.~\ref{fig:qual}c, $p{=}0.99$), while false alarms occur primarily during hesitant or re-approaching motions inside ultimately successful rollouts (Fig.~\ref{fig:qual}d, $p{=}0.97$).
Additional error examples appear in Appendix~\ref{supp:errors}.

%% file: sec/5_conclusion.tex
\section{Limitations and Conclusion}
\label{sec:conclusion}

\paragraph{Limitations.}
Our study highlights four limitations that point to clear directions for future work:
\begin{enumerate}
  \item \textbf{Failure-data scale and hard completion negatives:} Temporally localized anomalies account for only 2.4\% of our training mix, and completion negatives are sampled solely at segment midpoints. Scaling real-robot and multi-simulator failure supervision alongside failed-terminal and near-completion negatives could further sharpen judgment boundaries.
  \item \textbf{Threshold transfer across embodiments:} While \jev's ROC curves dominate all baselines across nearly all operating points, optimal operating thresholds can shift slightly across unseen cameras and tasks. Lightweight threshold selection using a handful of nominal rollouts per deployment remains good practice.
  \item \textbf{Planner and recovery ceiling:} Fast, accurate flags are necessary but not sufficient for end-to-end success: as seen in CaP-X Restack (38 alarmed episodes yielding 22 recoveries), final success still depends on the VLM brain's ability to synthesize an effective recovery plan from the flagged state.
  \item \textbf{Pure-RGB observability:} Operating purely on RGB frames keeps \jev policy-agnostic, but cannot detect force-based failures (such as excessive torque or subtle slippage under full occlusion) without visible motion. Incorporating additional sensing modalities (such as proprioception, force, or tactile feedback) as optional inputs could make online execution judging more general across contact-rich tasks.
\end{enumerate}

\paragraph{Conclusion.}
We introduced \textbf{\jev}, a 4B policy-agnostic online visual-semantic judge unifying subtask-completion verification and execution-anomaly detection in a single \textbf{29.0\,ms} (34.5\,FPS) streaming forward pass.
Trained on a large-scale temporally grounded monitoring corpus alongside general reasoning data, \jev outperforms frontier decision APIs, large open VLMs, and specialized robot reward models across unseen robots and tasks without degrading average general reasoning, transfers zero-shot to real-robot manipulation with far fewer false alarms, and yields strong closed-loop gains in Code-as-Policy recovery and real-time dynamic manipulation.
We will publicly release \jev's weights, failure dataset, evaluation suite, and accelerated inference code.

%% file: sec/X_appendix.tex
\clearpage
\setcounter{table}{0}
\setcounter{figure}{0}
\renewcommand{\thetable}{S\arabic{table}}
\renewcommand{\thefigure}{S\arabic{figure}}
\setcounter{section}{0}
\renewcommand{\thesection}{\Alph{section}}
\renewcommand{\theHsection}{supp.\Alph{section}}
\renewcommand{\theHsubsection}{supp.\Alph{section}.\arabic{subsection}}
\renewcommand{\theHtable}{supp.\arabic{table}}
\renewcommand{\theHfigure}{supp.\arabic{figure}}
\maketitlesupplementary

\noindent\textbf{Contents}\par\vspace{2pt}
{\small
\noindent\hyperref[supp:eval]{\textbf{\ref*{supp:eval}\quad Evaluation}}\dotfill\pageref*{supp:eval}\par
\noindent\hspace{1.2em}\hyperref[supp:protocol]{\ref*{supp:protocol}\quad Evaluation protocol}\dotfill\pageref*{supp:protocol}\par
\noindent\hspace{1.2em}\hyperref[supp:perbench]{\ref*{supp:perbench}\quad Per-source and per-benchmark results}\dotfill\pageref*{supp:perbench}\par
\noindent\hspace{1.2em}\hyperref[supp:roc]{\ref*{supp:roc}\quad ROC curves per test set}\dotfill\pageref*{supp:roc}\par
\noindent\hyperref[supp:data]{\textbf{\ref*{supp:data}\quad Data}}\dotfill\pageref*{supp:data}\par
\noindent\hspace{1.2em}\hyperref[supp:construction]{\ref*{supp:construction}\quad Data construction}\dotfill\pageref*{supp:construction}\par
\noindent\hspace{1.2em}\hyperref[supp:failstats]{\ref*{supp:failstats}\quad Failure data statistics and examples}\dotfill\pageref*{supp:failstats}\par
\noindent\hyperref[supp:impl]{\textbf{\ref*{supp:impl}\quad Implementation and efficiency}}\dotfill\pageref*{supp:impl}\par
\noindent\hspace{1.2em}\hyperref[supp:training]{\ref*{supp:training}\quad Training and implementation details}\dotfill\pageref*{supp:training}\par
\noindent\hspace{1.2em}\hyperref[supp:baselines]{\ref*{supp:baselines}\quad Baseline interfaces and decision protocol}\dotfill\pageref*{supp:baselines}\par
\noindent\hspace{1.2em}\hyperref[supp:timing]{\ref*{supp:timing}\quad Timing protocol and acceleration}\dotfill\pageref*{supp:timing}\par
\noindent\hyperref[supp:analysis]{\textbf{\ref*{supp:analysis}\quad Further analysis}}\dotfill\pageref*{supp:analysis}\par
\noindent\hspace{1.2em}\hyperref[supp:ablation]{\ref*{supp:ablation}\quad Ablation details}\dotfill\pageref*{supp:ablation}\par
\noindent\hspace{1.2em}\hyperref[supp:errors]{\ref*{supp:errors}\quad Where Glancer errs}\dotfill\pageref*{supp:errors}\par
\noindent\hspace{1.2em}\hyperref[supp:progress]{\ref*{supp:progress}\quad Completion along subtask progress}\dotfill\pageref*{supp:progress}\par
\noindent\hyperref[supp:agent]{\textbf{\ref*{supp:agent}\quad Agent experiments}}\dotfill\pageref*{supp:agent}\par
\noindent\hspace{1.2em}\hyperref[supp:capx]{\ref*{supp:capx}\quad Anomaly recovery with CaP-X}\dotfill\pageref*{supp:capx}\par
\noindent\hspace{1.2em}\hyperref[supp:loadtrain]{\ref*{supp:loadtrain}\quad Real-time timing (RoboDyna LoadTrain)}\dotfill\pageref*{supp:loadtrain}\par
\noindent\hspace{1.2em}\hyperref[supp:agentA]{\ref*{supp:agentA}\quad Hierarchical VLA gating on LIBERO-10}\dotfill\pageref*{supp:agentA}\par
\noindent\hspace{1.2em}\hyperref[supp:prompts]{\ref*{supp:prompts}\quad Query prompt templates}\dotfill\pageref*{supp:prompts}\par
\noindent\hyperref[supp:release]{\textbf{\ref*{supp:release}\quad Release and licenses}}\dotfill\pageref*{supp:release}\par
}\vspace{6pt}

\section{Evaluation}\label{supp:eval}
\subsection{Evaluation protocol}\label{supp:protocol}

\paragraph{Training overlap.}
The overlap labels describe \jev's fine-tuning.
\emph{New videos} means that the source supplies training data, while all questions from each test parent video remain outside training.
\emph{Unseen tasks} means that the source supplies training data but the test tasks supply no training data of any type.
\emph{Unseen source} means that the dataset supplies no fine-tuning data.
The pretraining data of the base model and the training data of the external baselines are unknown.

\paragraph{RoboDojo sampling.}
We sample 600 evaluation windows from the 14{,}077 labeled RoboDojo test windows.
Each of four held-out tasks contributes 75 failure-event positives (stratified by event type and policy) and 75 public successful-rollout negatives (stratified by policy).
Selection uses no model predictions or scores.

\paragraph{Metrics and intervals.}
All comparisons use fixed default thresholds with no threshold fitting: 0.5 for decision models (selecting the higher-scoring option), and for Robometer $s>0.75$ on anomalies (following the five-frame progress-monitoring rule $r<-0.5$ of its paper; its additional success-head override is evaluated in Sec.~\ref{supp:baselines}) and 0.5 on its success head for completion.
Pooled BA and AUROC are computed per test set, treating every window of a successful rollout as normal (including windows where the policy recovers from a minor error); spatial and causal accuracy is the equal-weight mean over the seven benchmarks.
Gemini Decision's safety refusals count as incorrect for BA and are excluded from AUROC (paired AUROC differences use only questions where both models return valid scores).
Unless noted otherwise, 95\% confidence intervals are percentile bootstrap intervals over shared parent-video group resamples (preserving multi-video groupings): 10{,}000 resamples for ablation and resolution tables, and 1{,}000 for ROC bands and spatial/causal resolution deltas; Wilson 95\% intervals are used for binary proportions in Tab.~\ref{tab:suppl-label-audit} and CaP-X.

\paragraph{Checkpoint selection.}
We validate every 6{,}000 steps on 13{,}524 unique validation questions using the mean of completion BA (averaging robot and egocentric source groups equally) and anomaly BA across tasks with both positive events and successful-rollout negatives.
Validation scores at steps 6k, 12k, 18k, 24k, 30k, and 35k are 81.9, 83.7, 82.5, 82.4, 81.9, and 82.8\%, respectively; we report the top-scoring 12{,}000-step checkpoint throughout.

\paragraph{Image resolution.}
The main evaluation resizes each image to 65{,}536--262{,}144 pixels (e.g., $640\times480$ frames to $576\times416$; Tab.~\ref{tab:suppl-baseline-res}), whereas training and streaming inference cap frames at $256\times256$ pixels ($384\times384$ for spatial questions).
Table~\ref{tab:suppl-resolution} summarizes the effect of evaluating at the training resolution: accuracy changes little on pooled ID completion and spatial/causal reasoning, drops modestly on RoboDojo, and drops most on RoboCerebra ($-$8.42 BA), where most frames are $512\times512$ (388/404 questions) and training resolution reduces visual tokens from 256 to 64.
Nearly all of the RoboCerebra drop comes from unfinished subtasks judged complete (49 correct only at full size vs.\ 13 only at training size; completed subtasks are 23 vs.\ 25).
Upsampling the $256\times256$ frames back to $512\times512$ before encoding---adding no new pixel content while restoring the 256-token budget---recovers most of the gap (Tab.~\ref{tab:suppl-resolution}b), showing that visual token budget accounts for most of the drop.
Full resolution is therefore safer on fine-grained scenes like RoboCerebra, whereas $256\times256$ loses little elsewhere and delivers the 29.0\,ms streaming latency.

\begin{table}[t]
  \centering
  \scriptsize
  \setlength{\tabcolsep}{3pt}
  \caption{\textbf{Image resolution and visual token budget.} Top: paired change ($\Delta$, training $256\times256$ minus full resolution; 10{,}000 parent-video resamples, 1{,}000 for spatial/causal). Bottom: RoboCerebra ($512\times512$) upsampling test separating pixel content from visual token count.}
  \label{tab:suppl-resolution}
  \begin{tabular}{@{}lrr@{}}
    \toprule
    \multicolumn{3}{@{}l}{\emph{(a) Training vs.\ full resolution (paired $\Delta$ points)}} \\
    Test set & $\Delta$ BA / Acc & 95\% CI \\
    \midrule
    Subtask completion (ID pooled) & $-$0.10 & [$-$0.92, +0.67] \\
    RoboDojo anomaly & $-$3.33 & [$-$6.22, $-$0.49] \\
    RoboCerebra completion & $-$8.42 & [$-$13.04, $-$4.08] \\
    Spatial \& causal (7-bench mean) & \qoneEt{} & \qoneEtCI{} \\
    \midrule
    \multicolumn{3}{@{}l}{\emph{(b) RoboCerebra token-budget diagnosis}} \\
    Input setting (visual tokens/frame) & BA (\%) & AUROC (\%) \\
    \midrule
    Training size ($256\times256$, 64 tok) & 71.3 & 81.3 \\
    Upsampled bicubic ($256\to512$, 256 tok) & 75.0 & 86.5 \\
    Upsampled nearest ($256\to512$, 256 tok) & 78.2 & 86.9 \\
    Full size ($512\times512$, 256 tok) & 79.7 & 88.5 \\
    \bottomrule
  \end{tabular}
\end{table}

\subsection{Per-source and per-benchmark results}\label{supp:perbench}

Tables~\ref{tab:supplA-completion}--\ref{tab:supplA-anomaly} give the results for the unaccelerated \jev checkpoint at step 12,000 and the baselines.
The relation column uses the labels of Sec.~\ref{supp:protocol}: NV (new videos), UT (unseen tasks), and US (unseen source).
The base model is not fine-tuned.

\begin{table*}[t]
\centering
\scriptsize
\setlength{\tabcolsep}{2.5pt}
\caption{Subtask completion BA (\%) by source. The last row pools all questions from training sources, as in Tab.~\ref{tab:main}. Bold: best; underline: second best in each row.}
\label{tab:supplA-completion}
\begin{tabular}{@{}llr*{7}{r}@{}}
\toprule
Source & Relation & $n$ & \shortstack{TypeSafe Jev\\1.14} & \shortstack{Gemini\\Decision} & JEV-27B-VL & Qwen3.8-27B & Valen-4B & \shortstack{Qwen3.5-4B\\(base)} & \jev \\
\midrule
AgiBot World 2026 & NV & 200 & \underline{81.00} & 73.00 & 79.00 & 74.00 & 68.00 & 59.50 & \textbf{92.50} \\
AgiBot World Beta & NV & 406 & \underline{67.73} & 67.24 & \underline{67.73} & 65.52 & 59.36 & 58.37 & \textbf{95.07} \\
EBench & NV & 200 & 66.00 & 67.00 & \underline{68.50} & 66.50 & 65.50 & 58.00 & \textbf{97.00} \\
Galaxea Open-World & NV & 400 & 60.00 & 55.75 & \underline{63.00} & 56.00 & 60.00 & 53.50 & \textbf{78.75} \\
InternData-A1 & NV & 400 & 68.25 & 66.25 & \underline{74.00} & 72.75 & 66.25 & 59.75 & \textbf{93.25} \\
RH20T & NV & 402 & \underline{57.21} & 51.99 & 51.00 & 52.99 & 53.48 & 52.74 & \textbf{79.10} \\
RoboCasa & NV & 200 & \underline{64.00} & 53.50 & 60.50 & 60.50 & 61.50 & 60.00 & \textbf{99.00} \\
RoboDojo & NV & 400 & 60.00 & 58.00 & \underline{63.75} & 63.50 & 54.50 & 49.00 & \textbf{92.00} \\
RoboTwin 2.0 & NV & 400 & 59.50 & \underline{59.75} & 54.75 & 57.75 & 56.75 & 56.25 & \textbf{88.25} \\
\midrule
Ego4D & NV & 668 & \underline{55.69} & 52.54 & 51.95 & 51.95 & 47.46 & 52.10 & \textbf{79.19} \\
E10K & NV & 1202 & 53.91 & \underline{55.32} & 48.59 & 52.58 & 51.16 & 52.08 & \textbf{82.70} \\
\midrule
LIBERO & US & 400 & 82.00 & 73.00 & 83.00 & \underline{84.00} & 72.75 & 65.75 & \textbf{95.75} \\
RoboCerebra & US & 404 & 73.27 & 68.32 & \underline{73.76} & 68.07 & 67.08 & 56.19 & \textbf{79.70} \\
\midrule
Training sources pooled & NV & 4,878 & \underline{60.23} & 58.30 & 58.41 & 58.63 & 55.92 & 54.37 & \textbf{86.37} \\
\bottomrule
\end{tabular}
\end{table*}

\begin{table*}[t]
\centering
\scriptsize
\setlength{\tabcolsep}{2.5pt}
\caption{Accuracy (\%) on the seven spatial and causal benchmarks. The last row averages the seven benchmark accuracies. Bold: best; underline: second best in each row.}
\label{tab:supplA-spatial}
\begin{tabular}{@{}llr*{7}{r}@{}}
\toprule
Benchmark & Relation & $n$ & \shortstack{TypeSafe Jev\\1.14} & \shortstack{Gemini\\Decision} & JEV-27B-VL & Qwen3.8-27B & Valen-4B & \shortstack{Qwen3.5-4B\\(base)} & \jev \\
\midrule
CV-Bench & US & 2638 & \textbf{89.95} & 86.66 & \underline{88.25} & 85.37 & 85.71 & 82.94 & 86.32 \\
RoboSpatial-Home & US & 228 & \textbf{86.40} & 72.37 & 71.05 & 70.18 & \underline{74.56} & 55.70 & 72.81 \\
VSI-Bench (choice)$^\ddagger$ & US & 2490 & \textbf{59.00} & 47.99 & \underline{58.80} & 54.10 & 54.22 & 49.76 & 57.23 \\
CausalSpatial & US & 1487 & 54.74 & \underline{55.08} & \textbf{55.62} & 52.39 & 47.55 & 50.24 & 51.65 \\
MMSI & US & 1000 & \textbf{36.50} & 35.70 & \textbf{36.50} & \underline{36.10} & 33.80 & 31.00 & 32.40 \\
CausalVidQA (MC) & US & 1200 & 81.25 & 81.33 & \textbf{81.83} & \underline{81.67} & 78.33 & 78.00 & 77.25 \\
ERQA & US & 399 & 53.38 & \textbf{59.65} & \underline{54.64} & 49.87 & 44.11 & 43.61 & 42.11 \\
\midrule
Benchmark mean & US & 9,442 & \textbf{65.89} & 62.68 & \underline{63.81} & 61.38 & 59.75 & 55.89 & 59.96 \\
\bottomrule
\end{tabular}
\end{table*}

$^\ddagger$We train on VSI image data from the same series.
The evaluated VSI-Bench videos come from different datasets.
The other six benchmarks supply no data to our fine-tuning.

\begin{table*}[t]
\centering
\scriptsize
\setlength{\tabcolsep}{2.5pt}
\caption{Execution anomaly BA / AUROC (\%). Each RoboDojo task pairs failure-event windows with successful-rollout windows, and the WFB groups follow Tab.~\ref{tab:ood}. Bold: best; underline: second best in each column, for BA and AUROC separately.}
\label{tab:supplA-anomaly}
\begin{tabular}{@{}l*{8}{c}@{}}
\toprule
Model & \shortstack{Cover blocks\\UT, $n=150$} & \shortstack{Deposit coin\\UT, $n=150$} & \shortstack{General pickup\\UT, $n=150$} & \shortstack{Stack blocks\\UT, $n=150$} & \shortstack{RoboDojo\\UT, $n=600$} & \shortstack{WFB RoboTwin\\NV, $n=736$} & \shortstack{WFB RoboTwin\\UT, $n=119$} & \shortstack{WFB LIBERO\\US, $n=919$} \\
\midrule
TypeSafe Jev 1.14 & \underline{70.00} / 78.86 & 65.33 / \underline{81.83} & 58.67 / 65.98 & \underline{74.67} / \underline{81.15} & \underline{67.17} / 74.64 & \underline{75.23} / 83.75 & \underline{87.99} / \textbf{93.11} & \underline{79.48} / \underline{88.27} \\
Gemini Decision & 51.33 / 52.53 & 51.33 / 51.11 & 53.33 / 64.28 & 52.00 / 57.05 & 52.00 / 56.33 & 63.01 / \underline{85.35} & 57.11 / 71.60 & 69.07 / 78.28 \\
JEV-27B-VL & 68.67 / \underline{79.88} & \underline{70.00} / 76.20 & 50.67 / 72.32 & 57.33 / 78.25 & 61.67 / \underline{75.20} & 67.30 / 79.38 & 69.61 / 90.05 & 69.08 / 79.02 \\
Qwen3.8-27B & 58.67 / 60.71 & 49.33 / 60.31 & 58.00 / 61.63 & 54.67 / 63.68 & 55.17 / 59.59 & 61.01 / 70.11 & 62.25 / 80.94 & 68.79 / 70.91 \\
Valen-4B & 50.67 / 73.26 & 52.00 / 72.96 & 52.00 / 72.05 & 54.67 / 77.03 & 52.33 / 72.72 & 53.17 / 69.00 & 50.00 / 63.26 & 58.50 / 74.22 \\
Qwen3.5-4B (base) & 50.00 / 56.69 & 48.67 / 55.35 & 52.00 / 56.12 & 48.67 / 58.65 & 49.83 / 54.58 & 49.79 / 59.03 & 47.30 / 55.41 & 58.67 / 63.35 \\
Robometer & 54.00 / 60.96 & \underline{70.00} / 80.04 & \underline{64.67} / \underline{82.28} & 57.33 / 68.91 & 61.50 / 72.86 & 66.70 / 78.80 & 80.39 / 85.47 & 65.57 / 75.95 \\
\jev & \textbf{77.33} / \textbf{87.89} & \textbf{76.00} / \textbf{90.58} & \textbf{80.00} / \textbf{92.75} & \textbf{83.33} / \textbf{90.31} & \textbf{79.17} / \textbf{88.25} & \textbf{82.35} / \textbf{90.37} & \textbf{88.97} / \underline{92.10} & \textbf{84.29} / \textbf{92.16} \\
\bottomrule
\end{tabular}
\end{table*}

Robometer's results on subtask completion are in Tab.~\ref{tab:suppl-robometer-completion}.
Its training data include part of LIBERO and RH20T, the Alpha release of AgiBot World, and Galaxea Open-World for its preference objective only.
WFB supplies no fine-tuning data.
Its RoboTwin seen tasks occur in our completion data, while its unseen tasks and the four RoboDojo anomaly tasks occur in none of our training data.

On RoboDojo, raising the threshold trades recall for fewer false alarms: at TypeSafe Jev~1.14's 61.7\% (185/300) event recall, \jev reduces successful-rollout false alarms to 10.7\%, compared with 27.3\% for TypeSafe (Fig.~\ref{fig:suppl-roc}e).

\subsection{ROC curves per test set}\label{supp:roc}
\begin{figure*}[t]
  \centering
  \includegraphics[width=\textwidth]{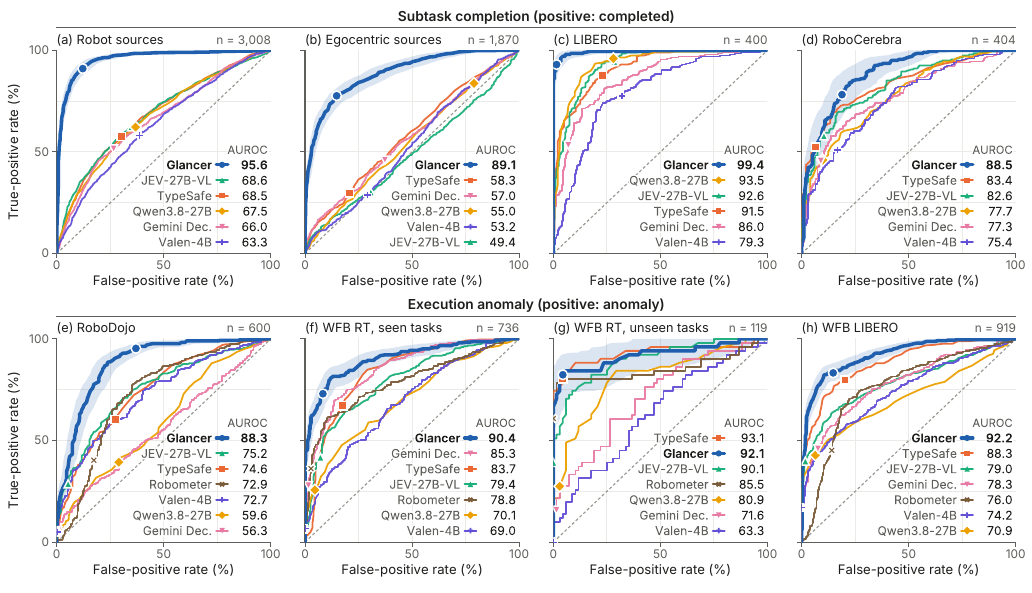}
  \caption{\textbf{ROC curves per test set.} (a, b) Subtask questions from sources used in training, split into robot and egocentric sources. (c, d) Subtask questions from unseen sources. (e--h) Anomaly questions. RT: RoboTwin 2.0. Gemini Dec.: Gemini Decision.}
  \label{fig:suppl-roc}
\end{figure*}

Fig.~\ref{fig:suppl-roc} breaks down the pooled ROC curves of Fig.~\ref{fig:roc} by individual test set (excluding refusals and invalid answers).
Dots mark default operating points (0.5 for decision models, 0.75 for Robometer), and shaded bands show 95\% parent-video bootstrap intervals for \jev (1{,}000 resamples).

\section{Data}\label{supp:data}
\subsection{Data construction}\label{supp:construction}

\paragraph{Subtask completion.}
From the nine robot and two egocentric sources in Sec.~\ref{sec:data}, each eligible native subtask segment yields a positive at its last annotated frame and a negative at its midpoint, each queried with four timepoints spaced 0.5\,s apart (using up to three native camera views for robot sources).

\paragraph{Failure-data collection.}
We collect policy rollouts on RoboTwin 2.0 ($\pi_{0.5}$, X-VLA, Fast-WAM) and RoboCasa ($\pi_0$, $\pi_{0.5}$), label outcomes via simulator success signals while excluding incomplete or execution-error runs (3{,}977 on RoboTwin 2.0), and combine them with public RoboDojo rollouts (Tab.~\ref{tab:suppl-data-new}).
Although RoboCasa policies fail more often, they yield far fewer training pairs because most failures lack a discrete visual event: 71\% of labeled failed rollouts contain no event (vs.\ 8\% on RoboTwin 2.0), and 85\% of labeled events are timeout stalls, which we exclude as positives.

\begin{table}[t]
  \centering
  \caption{\textbf{Our rollouts, from collection to training.} Videos: distinct rollout videos used by the training questions. Each positive--negative pair may be shown more than once during training. A usable event is one that is neither a stall nor marked uncertain.}
  \label{tab:suppl-data-new}
  \footnotesize
  \setlength{\tabcolsep}{4pt}
  \begin{tabular}{@{}lrr@{}}
    \toprule
    & RoboTwin 2.0 & RoboCasa \\
    \midrule
    Tasks / policies run & 33 / 3 & 13 / 2 \\
    Rollouts & 55{,}441 & 46{,}757 \\
    \quad Successful & 26{,}782 & 15{,}031 \\
    \quad Failed & 24{,}682 & 31{,}726 \\
    Failed rollouts labeled & 20{,}746 & 26{,}381 \\
    \quad with a usable event & 13{,}645 & 549 \\
    Usable events & 25{,}478 & 555 \\
    \midrule
    Training tasks / policies & 24 / 3 & 9 / 2 \\
    Training videos & 10{,}595 & 173 \\
    Training pairs & 8{,}765 & 122 \\
    \bottomrule
  \end{tabular}
\end{table}

\paragraph{Anomaly-event annotation.}
GPT-6.1 Terra labels the failure events in each failed video.
It first views the whole video, then looks more closely at suspected intervals.
Each event has a type, start and end times, and a short description of the visible evidence.
The types are missed grasp, slip or drop, unintended contact, premature release, misalignment, stall, and other.
The model may return no event, and it keeps anomalies that the policy later recovers from.
Without stalls and events marked uncertain, this gives 24{,}784 RoboDojo events, 25{,}478 RoboTwin events, and 555 RoboCasa events, 50{,}817 in total, including those in the RoboDojo validation and test sets.

\paragraph{Filtering and balancing.}
We drop events that the model marks as uncertain, events that need context outside the window, and contacts described as minor and harmless.
For our own rollouts, we also drop anomalies in which an object moves by itself or disappears.
Each positive is an eight-frame window, 0.25\,s apart, that ends at the event end.
It is paired with a window taken at the same elapsed time from a successful rollout of the same policy, task, and scene configuration.
From 19{,}841 candidate events in our rollouts, we remove 2{,}051 in held-out test tasks, 8{,}298 that occur later than a cutoff drawn from successful-rollout durations, so that late timing alone does not reveal a failure, and 605 with no matching successful rollout.
This leaves 8{,}887 pairs.
As in evaluation, every window of a successful rollout counts as normal.
RoboDojo supplies 36{,}598 training questions, balanced within task and scene type.
With the 17{,}774 questions from our rollouts, the anomaly training pool has 54{,}372 questions.
Tab.~\ref{tab:data} reports the share of each kind of data among the training samples.

\paragraph{Human audit of the labels.}
We checked a random sample of the labels by hand, without seeing them.
Before annotation, we wrote a rubric that follows the type definitions in the GPT prompt.
The sample has 300 anomaly windows from training, 100 anomaly windows from the RoboDojo test set, and 100 windows from successful rollouts, 70 from training and 30 from the test set.
Each question shows the eight input frames and the instruction.
The annotator answers anomaly, no anomaly, unclear, or simulator fault, and picks one or more types for an anomaly.
We weight each answer by its inverse sampling probability.

Tab.~\ref{tab:suppl-label-audit} gives the share of windows in which the annotator agrees with the label, without the 19 unclear answers.
Counting them as disagreements lowers each anomaly row by at most 2.1 points.
On the 474 windows with a clear anomaly or no-anomaly answer, GPT and the annotator agree on 94.3\%, and Cohen's $\kappa$ is 0.81 (95\% CI 0.74--0.88).
Both are computed on the raw sample, which has four anomaly windows for each normal window.
By source, the agreement on training anomalies is 98.2\% for RoboDojo and 90.4\% for RoboTwin 2.0, where 6 of 82 windows show simulator faults.
We audit the precision of the labeled events, not their completeness, so some failure events may remain unlabeled.

In 16 of the 100 successful-rollout windows, the annotator observes an anomaly; because even ultimately successful rollouts can contain intermediate failures that the policy later recovers from---and all windows from successful rollouts are labeled normal---this lowers normal-label agreement in Tab.~\ref{tab:suppl-label-audit} and means that some apparent false alarms on successful rollouts may reflect real intermediate failures.
Fine-grained event-type agreement is lower (56\%) due to overlapping categories (e.g., premature release vs.\ misalignment), but training and evaluation use only binary anomaly presence.

\begin{table}[t]
  \centering
  \caption{\textbf{Human audit of the labels.} Share of windows in which the annotator agrees with the label, weighted by inverse sampling probability, without unclear answers. Intervals are 95\% Wilson intervals.}
  \label{tab:suppl-label-audit}
  \footnotesize
  \setlength{\tabcolsep}{4pt}
  \begin{tabular}{@{}llrrc@{}}
    \toprule
    Split & Label & $n$ & Agree (\%) & 95\% CI \\
    \midrule
    Training & Anomaly & 300 & 95.7 & 92.3--97.6 \\
    Test     & Anomaly & 100 & 97.5 & 91.1--99.4 \\
    Training & Normal  & 70  & 79.4 & 67.8--87.5 \\
    Test     & Normal  & 30  & 86.2 & 69.4--94.5 \\
    \bottomrule
  \end{tabular}
\end{table}

\subsection{Failure data statistics and examples}\label{supp:failstats}

\begin{figure}[!b]
  \centering
  \includegraphics[width=\linewidth]{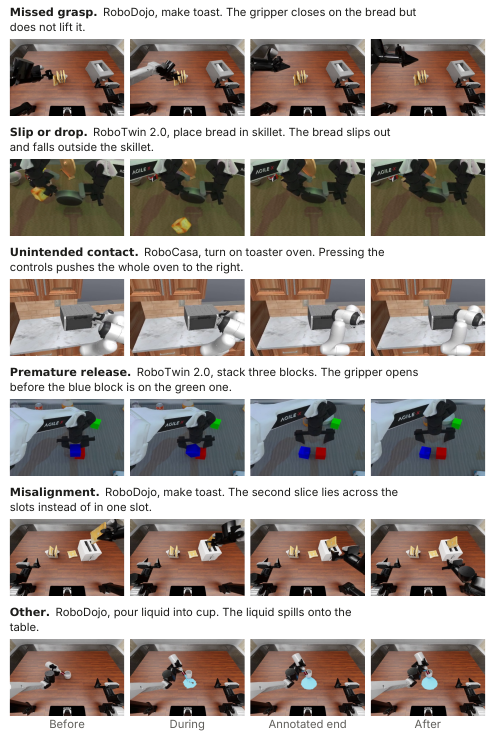}
  \caption{\textbf{One event of each type.} Each row shows frames before the event, during it, at its annotated end, and afterwards.}
  \label{fig:suppl-failure-examples}
\end{figure}

The failure dataset contains 50{,}817 usable events across 25{,}392 failed rollouts from 63 policies on 95 tasks (each counted rollout has at least one event; Tab.~\ref{tab:suppl-failure-types}).
Events last 2.1\,s at the median (IQR 1.2--4.4\,s), with a median of 2 events per failed rollout (IQR 1--3).
Fig.~\ref{fig:suppl-failure-examples} shows one representative training example per event type.

\begin{table}[t]
  \centering
  \caption{\textbf{Failure events by source and type.}}
  \label{tab:suppl-failure-types}
  \footnotesize
  \setlength{\tabcolsep}{3pt}
  \begin{tabular}{@{}lrrrr@{}}
    \toprule
    Event type & RoboDojo & RoboTwin 2.0 & RoboCasa & Total \\
    \midrule
    Missed grasp       & 9{,}600 & 9{,}513 & 45  & 19{,}158 \\
    Slip or drop       & 3{,}713 & 2{,}949 & 52  & 6{,}714 \\
    Unintended contact & 4{,}524 & 8{,}937 & 215 & 13{,}676 \\
    Premature release  & 1{,}783 & 750     & 2   & 2{,}535 \\
    Misalignment       & 3{,}732 & 1{,}895 & 28  & 5{,}655 \\
    Other              & 1{,}432 & 1{,}434 & 213 & 3{,}079 \\
    \midrule
    Total              & 24{,}784 & 25{,}478 & 555 & 50{,}817 \\
    \bottomrule
  \end{tabular}
\end{table}

\section{Implementation and efficiency}\label{supp:impl}
\subsection{Training and implementation details}\label{supp:training}

\paragraph{Training and readout.}
We fine-tune Qwen3.5-4B~\cite{qwen35} (bf16 backbone) with fp32 LoRA adapters~\cite{hu2022lora} (rank 32, $\alpha=64$, zero dropout; 69.0M trainable parameters) using AdamW (weight decay 0.01, gradient clipping 1.0) and global batch size 256 across 32 GPUs.
The learning rate warms up linearly over 32 steps to $5\times10^{-6}$ and decays linearly over a 35{,}000-step schedule; we report the validation-selected step 12{,}000 checkpoint.
Training frames are capped at $256\times256$ pixels ($384\times384$ for spatial questions), sampled under the capability shares of Tab.~\ref{tab:data} and per-source quotas of Tab.~\ref{tab:suppl-training-presentations} and shuffled once before training.
At inference, \jev scores all options in a single forward pass and selects the highest-scoring option without sampling.

\begin{table}[t]
  \centering
  \caption{\textbf{Training samples per source} up to the reported checkpoint. Anomaly rows for RoboTwin 2.0 and RoboCasa use rollouts collected by us.}
  \label{tab:suppl-training-presentations}
  \footnotesize
  \setlength{\tabcolsep}{2.5pt}
  \begin{tabular}{@{}llr@{}}
    \toprule
    Source & Type & Samples \\
    \midrule
    InternData-A1~\cite{interndataa1} & Completion & 592{,}108 \\
    AgiBot World Beta~\cite{agibotworld2025} & Completion & 361{,}784 \\
    AgiBot World 2026~\cite{agibotworld2025} & Completion & 10{,}442 \\
    EBench~\cite{ebench} & Completion & 94{,}221 \\
    Galaxea Open-World~\cite{galaxea2025} & Completion & 161{,}380 \\
    RH20T~\cite{fang2024rh20t} & Completion & 109{,}294 \\
    RoboCasa~\cite{nasiriany2024robocasa} & Completion & 145{,}827 \\
    RoboDojo~\cite{robodojo} & Completion & 52{,}291 \\
    RoboTwin 2.0~\cite{chen2025robotwin2} & Completion & 94{,}037 \\
    E10K~\cite{e10k} & Completion & 358{,}540 \\
    Ego4D~\cite{grauman2022ego4d} & Completion & 96{,}259 \\
    RoboDojo~\cite{robodojo} & Anomaly & 50{,}192 \\
    RoboTwin 2.0~\cite{chen2025robotwin2} & Anomaly & 24{,}038 \\
    RoboCasa~\cite{nasiriany2024robocasa} & Anomaly & 336 \\
    RefSpatial~\cite{zhou2025roborefer} & Spatial & 195{,}077 \\
    SAT~\cite{ray2024sat} & Spatial & 71{,}014 \\
    VSI~\cite{yang2025cambrians} & Spatial & 35{,}364 \\
    SenseNova-SI~\cite{sensenovasi} & Spatial & 141{,}814 \\
    VST~\cite{vst} & Spatial & 17{,}611 \\
    CLEVRER~\cite{yi2020clevrer} & Causal & 109{,}923 \\
    CoPhy~\cite{baradel2020cophy} & Causal & 171{,}250 \\
    CRIPP~\cite{patel2022cripp} & Causal & 17{,}679 \\
    CRAFT~\cite{ates2022craft} & Causal & 7{,}152 \\
    ContPhy~\cite{zheng2024contphy} & Causal & 500 \\
    JEV Distill Corpus v3~\cite{sargedev2026jevdistill} & Text-only judgment & 153{,}867 \\
    \midrule
    Total & & 3{,}072{,}000 \\
    \bottomrule
  \end{tabular}
\end{table}

\subsection{Baseline interfaces and decision protocol}\label{supp:baselines}

\paragraph{Inputs and prompts.}
All VLM and decision-model baselines receive identical images, prompts, and randomized option orders per question (preserving frame order, camera labels, and timestamps): 4 timepoints per camera (4--12 images) for completion, 8 images for anomaly detection, and 1--12 images for spatial/causal benchmarks.
Exact subtask and anomaly prompt templates appear in Sec.~\ref{supp:prompts}.

\paragraph{Interfaces and parsing.}
TypeSafe Jev 1.14 uses the public System One API (\texttt{jev-1.14.0}).
Gemini Decision uses the public Decisions REST API (\texttt{v1beta}, \texttt{gemini-decision-1}).
Both return a probability for each option.
JEV-27B-VL uses its local decision server at revision \texttt{3514d1d8}, with thinking off.
Valen-4B uses its local \texttt{shared\_state} interface at revision \texttt{255ed264}.
Both pass state, question, and options to their native prompt adapters.
Qwen3.8-27B runs locally in PyTorch with its non-thinking chat template; we apply a softmax to the logits of the option letters.
Because the prompt asks for only the option letter, the higher-scoring option at threshold 0.5 is the letter that the model is more likely to answer.
The Qwen3.5-4B base model uses the same readout as \jev (Sec.~\ref{supp:training}) without fine-tuning.
Decision models' predictions use argmax without parsing free text.
We do not fine-tune any baseline.
The Gemini API does not report a fixed model version.

\paragraph{Image resolution.}
Tab.~\ref{tab:suppl-baseline-res} gives the image size that each model receives.

\begin{table}[t]
\centering
\caption{\textbf{Image size given to each model} for three common source sizes, with visual tokens per image in parentheses. 640$\times$480 covers 46\% of the test images. $^\dagger$Size sent to the API; the server-side processing is not disclosed. Gemini token counts come from the API usage; TypeSafe does not report them. Robometer is not run on 1920$\times$1080 sources.}
\label{tab:suppl-baseline-res}
\scriptsize
\setlength{\tabcolsep}{2pt}
\begin{tabular}{@{}lccc@{}}
\toprule
Model & 640$\times$480 & 256$\times$256 & 1920$\times$1080 \\
\midrule
\begin{tabular}[c]{@{}l@{}}\jev, Qwen3.5-4B,\\Qwen3.8-27B, Valen-4B\end{tabular} & 576$\times$416 (234) & 256$\times$256 (64) & 672$\times$384 (252) \\
JEV-27B-VL & 640$\times$480 (300) & 256$\times$256 (64) & 1344$\times$768 (1{,}008) \\
Robometer & 640$\times$480 (300) & 256$\times$256 (64) & -- \\
TypeSafe Jev 1.14$^\dagger$ & 640$\times$480 & 280$\times$280 & 1568$\times$882 \\
Gemini Decision$^\dagger$ & 640$\times$480 (1{,}064) & 256$\times$256 (1{,}089) & 1920$\times$1080 (1{,}100) \\
\bottomrule
\end{tabular}
\end{table}

\paragraph{Invalid answers.}
Only Gemini Decision returns invalid answers: 97 safety refusals (0.55\% of its answers), comprising 79 subtask, six anomaly, and twelve spatial and causal answers.
Every other model returns a valid answer to every question.

\paragraph{Robometer.}
Local Robometer-4B (revision \texttt{beef63bc}) uses its official progress prompt and Qwen3-VL processor, outputting per-frame progress $u_1,\ldots,u_8$ and a per-frame success probability.
Following its paper's progress-monitoring rule, we compute the Pearson correlation $r$ of $u_4,\ldots,u_8$ with frame ordinals ($r=0$ if constant), define the anomaly score $s=(1-r)/2$, and flag an anomaly when $s>0.75$ ($r<-0.5$).
Because Robometer is trained with the rollout's first frame, we also evaluate its paper's inputs in Tab.~\ref{tab:suppl-robometer-input}: eight frames spaced evenly from frame~1, a 0.5\,s sliding window over frame-1-anchored inputs (flagging whenever five consecutive values have $r<-0.5$), and adding its online success-head override ($\ge 0.5$).
The sliding window raises false alarms on successful rollouts to $\approx$58\% (vs.\ 14--17\% with our default window), and Robometer remains below \jev on every benchmark under all four settings.

For subtask completion, we query Robometer's success head with the subtask text at its paper's 0.5 threshold under three input protocols (Tab.~\ref{tab:suppl-robometer-completion}): eight frames from subtask start, eight frames from video start, and \jev's 4-frame window.
Starting from subtask start works best (56.3 BA on training sources; 86.0 on LIBERO, which appears in its training data; 0.76\,s per camera view on one A800), whereas \jev's short window collapses accuracy to near chance (50.2--54.5 BA) even when varying prompts, camera views, thresholds, or using progress directly.
Across all settings, Robometer trails \jev by 9.8--30.1 BA points.

\begin{table}[t]
  \centering
  \caption{\textbf{Robometer with the input of its paper.} Cells are BA / AUROC (\%) on the anomaly sets. Bold: best; underline: second best in each column, for BA and AUROC separately. With the success check, AUROC ranks $s(1-p_{\text{succ}})$, our combination.}
  \label{tab:suppl-robometer-input}
  \footnotesize
  \setlength{\tabcolsep}{1.5pt}
  \resizebox{\columnwidth}{!}{\begin{tabular}{@{}lcccc@{}}
    \toprule
    Input & RoboDojo & \shortstack{WFB RT\\seen} & \shortstack{WFB RT\\unseen} & \shortstack{WFB\\LIBERO} \\
    \midrule
    Last eight frames (default) & 61.5 / \underline{72.9} & 66.7 / 78.8 & \underline{80.4} / 85.5 & \underline{65.6} / \underline{76.0} \\
    Eight frames from the first & 54.8 / 71.5 & 57.5 / 75.2 & 52.9 / 74.6 & 50.5 / 67.5 \\
    Sliding window & 62.8 / 65.9 & \underline{74.6} / \underline{79.9} & 58.8 / \underline{87.3} & 63.8 / 69.1 \\
    Sliding window + success check & \underline{65.0} / 72.2 & 68.7 / \underline{79.9} & 57.8 / 81.9 & 64.5 / 66.4 \\
    \midrule
    \jev & \textbf{79.2} / \textbf{88.3} & \textbf{82.3} / \textbf{90.4} & \textbf{89.0} / \textbf{92.1} & \textbf{84.3} / \textbf{92.2} \\
    \bottomrule
  \end{tabular}}
\end{table}

\begin{table}[t]
  \centering
  \caption{\textbf{Robometer's success head on subtask completion.} Cells are BA / AUROC (\%) at threshold 0.5. Training sources are the 4{,}878 questions from the 11 training sources of \jev. Bold: best in each column.}
  \label{tab:suppl-robometer-completion}
  \footnotesize
  \setlength{\tabcolsep}{3pt}
  \resizebox{\columnwidth}{!}{\begin{tabular}{@{}lccc@{}}
    \toprule
    Input & Training sources & LIBERO & RoboCerebra \\
    \midrule
    From subtask start & 56.3 / 63.0 & 86.0 / 92.4 & 70.1 / 78.4 \\
    From video start & 53.8 / 60.3 & 84.0 / 90.7 & 65.1 / 71.6 \\
    Same frames as \jev & 50.2 / 60.4 & 54.5 / 91.8 & 52.0 / 75.1 \\
    \midrule
    \jev & \textbf{86.4} / \textbf{93.5} & \textbf{95.8} / \textbf{99.4} & \textbf{79.7} / \textbf{88.5} \\
    \bottomrule
  \end{tabular}}
\end{table}

\subsection{Timing protocol and acceleration}\label{supp:timing}

\paragraph{Timing protocol.}
Call times are means over valid answers, with one call per question.
For \jev, Qwen3.5-4B, and Qwen3.8-27B, we time only the model computation, from the prepared input on the GPU to the option scores; image loading, preprocessing, and network are not timed.
JEV-27B-VL and Valen-4B start immediately before a local HTTP request and end after response parsing.
Their times include server preprocessing and waiting.
In a separate serial run on 1{,}000 sampled questions, server preprocessing takes 68\,ms of the 1{,}025\,ms mean for JEV-27B-VL and 152\,ms of 577\,ms for Valen-4B, and queueing is below 0.1\,ms.
For TypeSafe Jev 1.14 and Gemini Decision, we time the last successful API call, including network and server time.

Local models run on NVIDIA A800 GPUs, one question per request, at batch size 1.
Robometer averages 0.22\,s over the 2{,}374 anomaly questions.
Its time includes image loading, preprocessing, inference, and the score computation, at batch size 1.

\paragraph{Acceleration benchmark.}
Tab.~\ref{tab:suppl-timing-accel} compares the unaccelerated PyTorch, single-query, and streaming implementations of \jev across the evaluation suite, on one A800 at batch size 1, with frames of at most $256\times256$ pixels as in training.
We warm up each input shape once before timing.
Timing starts from decoded images in memory and ends when the answer is produced; it includes preprocessing and transfer to the GPU, but not model loading or image decoding.
Streaming requests reuse earlier frames and add two new frames per camera; the work done between requests is not timed.
In an additional experiment, we rerun the streaming implementation with one and three new frames per camera (Tab.~\ref{tab:suppl-timing-accel}).
Fewer new frames make a request faster, and accuracy changes little.

\begin{table}[t]
  \centering
  \caption{\textbf{Quality and speed at the training resolution.}
  Latency is the mean across the evaluation suite after warm-up.
  Binary sets report BA (\%).
  The seven spatial and causal benchmarks report correct counts, with set size in parentheses.
  Streaming columns give the number of new frames per camera; the 1- and 3-frame columns come from an additional run.
  Training relations are as in Tabs.~\ref{tab:supplA-completion}--\ref{tab:supplA-anomaly}.}
  \label{tab:suppl-timing-accel}
  \footnotesize
  \setlength{\tabcolsep}{1.7pt}
  \resizebox{\columnwidth}{!}{\begin{tabular}{@{}lrrrrr@{}}
    \toprule
    & & & \multicolumn{3}{c}{Streaming, new frames} \\
    \cmidrule(l){4-6}
    Set or metric & PyTorch & Single-query & 1 & 2 & 3 \\
    \midrule
    Mean time (ms) & 210.7 & 52.4 & 23.9 & 29.0 & 34.3 \\
    \midrule
    Subtask (4{,}878) & 86.26 & 86.16 & 86.16 & 86.22 & 86.14 \\
    LIBERO & 94.75 & 95.25 & 95.25 & 95.00 & 95.25 \\
    RoboCerebra & 71.29 & 71.53 & 71.04 & 71.53 & 70.79 \\
    RoboDojo & 75.83 & 76.50 & 76.17 & 76.83 & 76.50 \\
    WFB RT seen & 80.04 & 80.60 & 80.44 & 81.16 & 80.51 \\
    WFB RT unseen & 92.40 & 94.12 & 94.12 & 93.38 & 94.12 \\
    WFB LIBERO & 84.29 & 84.38 & 84.52 & 84.38 & 84.20 \\
    \midrule
    CV-Bench (2{,}638) & 2{,}265 & 2{,}263 & 2{,}262 & 2{,}263 & 2{,}265 \\
    RoboSpatial-Home (228) & 162 & 162 & 161 & 162 & 160 \\
    VSI-Bench (choice, 2{,}490) & 1{,}411 & 1{,}420 & 1{,}417 & 1{,}404 & 1{,}411 \\
    CausalSpatial (1{,}487) & 780 & 785 & 786 & 785 & 780 \\
    MMSI (1{,}000) & 306 & 300 & 303 & 303 & 305 \\
    CausalVidQA (MC, 1{,}200) & 915 & 916 & 918 & 917 & 918 \\
    ERQA (399) & 168 & 171 & 168 & 170 & 170 \\
    \bottomrule
  \end{tabular}}
\end{table}

\paragraph{Concurrent deployment.}
The 32-stream result in Sec.~\ref{sec:exp-offline} comes from a concurrent serving benchmark on one A800.
One process shares one model across 32 streams and answers one request at a time, with each stream submitting one 4-frame request per second (at most $256\times256$ pixels, 2 new frames per request, randomized phase shifted every 5\,s).
Between requests, the streaming implementation prepares reusable state for the next request; a request arriving early is computed in full.
Over 20\,s after a 2\,s warm-up (641 requests), end-to-end latency from scheduled arrival to option scores (excluding image decoding) has a mean of 68.6\,ms, median 62.5\,ms, 95th percentile 129.6\,ms, and maximum 184.4\,ms.

\section{Further analysis}\label{supp:analysis}
\subsection{Ablation details}\label{supp:ablation}

\paragraph{Design.}
All variants train for \abSteps{} steps with batch size 256 and the same learning-rate schedule as \jev.
Each variant is a single run.
The data ablations keep the base model, LoRA settings, optimizer, seed, and input processing.
Without subtask data, its share of training samples goes to spatial and causal questions, three spatial for every two causal.
Without anomaly data, or without spatial and causal data, the freed share goes to subtask questions.
Removing our new failure data deletes both failure positives and matched successful-rollout negatives from RoboTwin 2.0 and RoboCasa.
RoboDojo anomaly data remain.
Removing egocentric data deletes all egocentric training data.
In these two ablations, the freed share is split among the remaining data in proportion to their original shares.
The text-only judgment questions remain in every variant.
The 2B variant fine-tunes Qwen3.5-2B with the same data and settings.
Tab.~\ref{tab:suppl-ablation-details} gives all differences, with AUROC and paired 95\% intervals.

\begin{table*}[t]
\centering
\caption{\textbf{Complete ablation differences.} Entries are variant minus \jev in points, with paired 95\% intervals. Columns are the rows of Tab.~\ref{tab:ablation}. Subtask uses 4{,}878 questions, RoboDojo 600, WFB RoboTwin 855, LIBERO 400, RoboCerebra 404, and WFB LIBERO 919. BA and AUROC are pooled within each set. Spat./caus. is mean accuracy over seven benchmarks (9{,}442 questions). Intervals use 10{,}000 shared parent-video resamples per set. Spatial and causal benchmarks are resampled separately before averaging.}
\label{tab:suppl-ablation-details}
\scriptsize
\setlength{\tabcolsep}{2pt}
\resizebox{\textwidth}{!}{\begin{tabular}{@{}ll*{6}{c}@{}}
\toprule
Set & Metric & \shortstack{No subtask\\data} & \shortstack{No anomaly\\data} & \shortstack{No new failure\\data} & \shortstack{No egocentric\\data} & \shortstack{No spatial/\\causal data} & 2B model \\
\midrule
Subtask & BA & $-31.84$\,{\tiny$[-33.69,-29.87]$} & $-0.18$\,{\tiny$[-0.95,+0.58]$} & $-0.04$\,{\tiny$[-0.58,+0.44]$} & $-5.41$\,{\tiny$[-7.76,-2.69]$} & $-0.23$\,{\tiny$[-0.97,+0.50]$} & $-3.34$\,{\tiny$[-4.43,-2.27]$} \\
 & AUROC & $-36.06$\,{\tiny$[-38.66,-33.51]$} & $-0.03$\,{\tiny$[-0.37,+0.30]$} & $+0.26$\,{\tiny$[+0.01,+0.50]$} & $-3.42$\,{\tiny$[-5.44,-1.30]$} & $-0.06$\,{\tiny$[-0.46,+0.33]$} & $-1.56$\,{\tiny$[-2.22,-0.88]$} \\
\addlinespace[2pt]
RoboDojo & BA & $-0.17$\,{\tiny$[-3.36,+3.07]$} & $-28.00$\,{\tiny$[-30.99,-24.88]$} & $+3.00$\,{\tiny$[+0.60,+5.40]$} & $-1.50$\,{\tiny$[-3.86,+0.84]$} & $+0.83$\,{\tiny$[-1.87,+3.54]$} & $-5.33$\,{\tiny$[-9.04,-1.62]$} \\
 & AUROC & $-1.88$\,{\tiny$[-3.81,+0.05]$} & $-25.84$\,{\tiny$[-30.56,-21.10]$} & $+0.52$\,{\tiny$[-0.60,+1.66]$} & $+0.70$\,{\tiny$[-0.63,+2.08]$} & $+0.77$\,{\tiny$[-1.14,+2.67]$} & $-5.30$\,{\tiny$[-8.08,-2.67]$} \\
\addlinespace[2pt]
WFB RoboTwin & BA & $+0.94$\,{\tiny$[-1.61,+3.50]$} & $-30.20$\,{\tiny$[-33.18,-27.06]$} & $-11.32$\,{\tiny$[-14.24,-8.52]$} & $+0.72$\,{\tiny$[-1.34,+2.81]$} & $+1.46$\,{\tiny$[-0.50,+3.39]$} & $-8.86$\,{\tiny$[-12.31,-5.63]$} \\
 & AUROC & $+2.47$\,{\tiny$[+0.69,+4.41]$} & $-23.26$\,{\tiny$[-27.82,-18.74]$} & $-6.19$\,{\tiny$[-8.55,-3.93]$} & $+1.64$\,{\tiny$[+0.51,+2.87]$} & $+2.35$\,{\tiny$[+0.70,+4.18]$} & $-5.90$\,{\tiny$[-8.66,-3.22]$} \\
\addlinespace[2pt]
LIBERO & BA & $-18.25$\,{\tiny$[-22.52,-13.93]$} & $-0.75$\,{\tiny$[-3.03,+1.53]$} & $-2.00$\,{\tiny$[-3.85,0.00]$} & $-1.00$\,{\tiny$[-2.42,+0.26]$} & $-2.75$\,{\tiny$[-4.74,-0.82]$} & $-5.25$\,{\tiny$[-7.88,-2.76]$} \\
 & AUROC & $-14.70$\,{\tiny$[-18.39,-11.09]$} & $-0.04$\,{\tiny$[-0.58,+0.52]$} & $-0.13$\,{\tiny$[-0.58,+0.27]$} & $+0.20$\,{\tiny$[-0.08,+0.54]$} & $-0.51$\,{\tiny$[-1.08,-0.04]$} & $-1.16$\,{\tiny$[-2.23,-0.19]$} \\
\addlinespace[2pt]
RoboCerebra & BA & $-10.89$\,{\tiny$[-16.23,-5.80]$} & $-2.48$\,{\tiny$[-6.25,+1.64]$} & $-0.74$\,{\tiny$[-3.44,+1.82]$} & $-6.44$\,{\tiny$[-10.19,-2.91]$} & $-3.96$\,{\tiny$[-7.62,-0.47]$} & $-11.14$\,{\tiny$[-16.85,-5.71]$} \\
 & AUROC & $-12.89$\,{\tiny$[-17.34,-8.63]$} & $-2.55$\,{\tiny$[-5.21,-0.34]$} & $-1.38$\,{\tiny$[-2.71,-0.19]$} & $-7.24$\,{\tiny$[-10.36,-4.28]$} & $-2.19$\,{\tiny$[-4.66,-0.06]$} & $-11.95$\,{\tiny$[-17.06,-7.17]$} \\
\addlinespace[2pt]
WFB LIBERO & BA & $+2.03$\,{\tiny$[-0.16,+4.40]$} & $-23.11$\,{\tiny$[-26.37,-19.80]$} & $-2.56$\,{\tiny$[-4.94,-0.22]$} & $-2.04$\,{\tiny$[-4.27,+0.22]$} & $-8.53$\,{\tiny$[-11.19,-5.93]$} & $-6.37$\,{\tiny$[-9.33,-3.40]$} \\
 & AUROC & $+0.84$\,{\tiny$[-0.42,+2.14]$} & $-18.77$\,{\tiny$[-21.90,-15.79]$} & $-2.35$\,{\tiny$[-3.72,-1.03]$} & $-1.12$\,{\tiny$[-2.42,+0.15]$} & $-7.01$\,{\tiny$[-8.69,-5.39]$} & $-5.12$\,{\tiny$[-7.32,-2.99]$} \\
\addlinespace[2pt]
Spat./caus. & Acc. & $-0.74$\,{\tiny$[-1.82,+0.34]$} & $-0.53$\,{\tiny$[-1.31,+0.27]$} & $-0.70$\,{\tiny$[-1.38,-0.04]$} & $-0.24$\,{\tiny$[-1.07,+0.59]$} & $-2.35$\,{\tiny$[-3.64,-1.07]$} & $-4.88$\,{\tiny$[-6.27,-3.45]$} \\
\bottomrule
\end{tabular}}
\end{table*}

\paragraph{Egocentric split.}
Without egocentric data, subtask BA changes by $-15.83$ [$-20.42$, $-12.42$] on the egocentric sources of our test (1{,}870 questions) and by $+1.06$ [$+0.36$, $+1.81$] on its robot sources (3{,}008).

\paragraph{Anomaly negatives.}
In earlier short runs, using demonstrations as negatives led to false alarms on \fprDemoNegB\% of successful-rollout windows in the validation set; we therefore train with successful-rollout negatives.

\subsection{Where Glancer errs}\label{supp:errors}
\begin{figure*}[t]
  \centering
  \setlength{\tabcolsep}{3pt}
  \begin{tabular}{@{}p{0.485\textwidth}p{0.485\textwidth}@{}}
    \includegraphics[width=\linewidth]{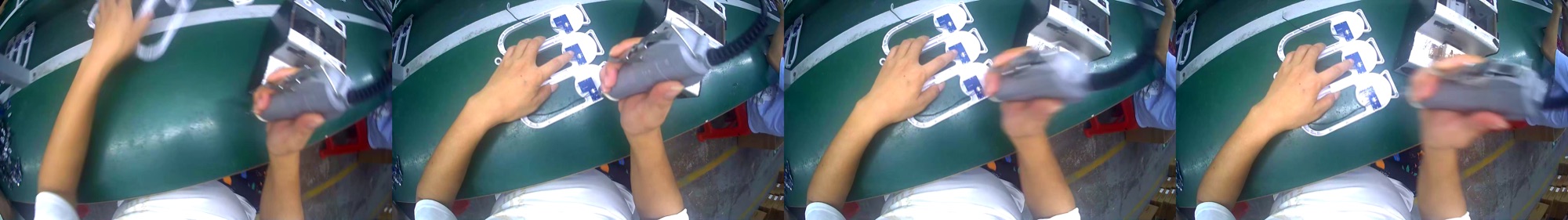} &
    \includegraphics[width=\linewidth]{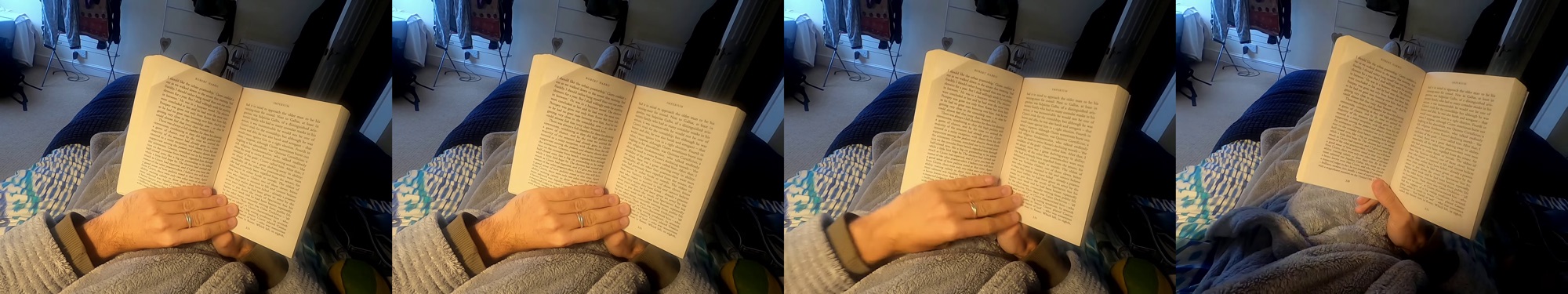} \\
    \footnotesize\textbf{(a) Missed completion, E10K.} ``Drive a screw into the frame assembly.'' The screw is small beneath the driver. &
    \footnotesize\textbf{(b) Missed completion, Ego4D.} ``Release the book with the left hand while continuing to support it with the right hand.'' The left hand leaves the book. \\[3pt]
    \includegraphics[width=\linewidth]{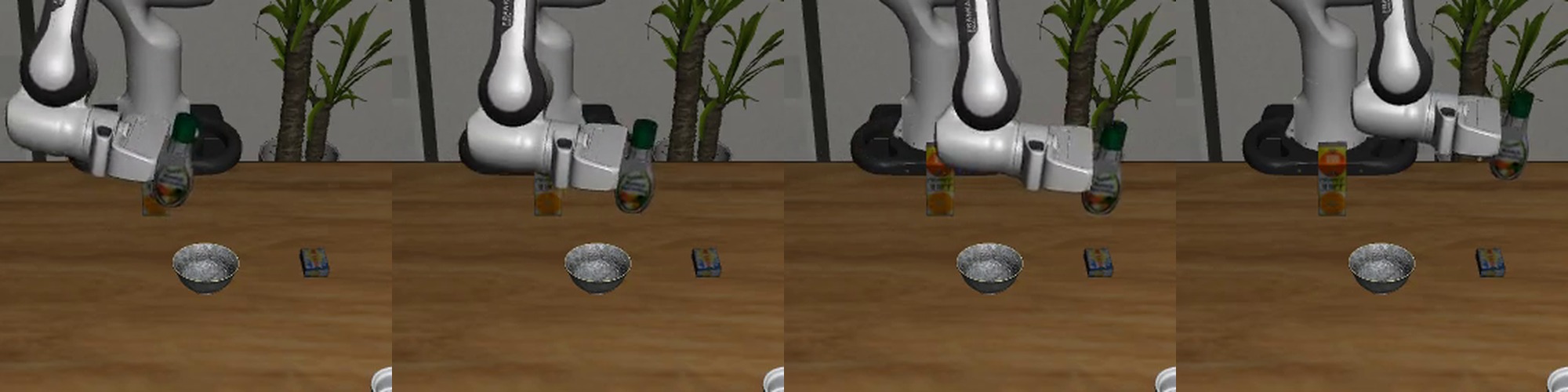} &
    \includegraphics[width=\linewidth]{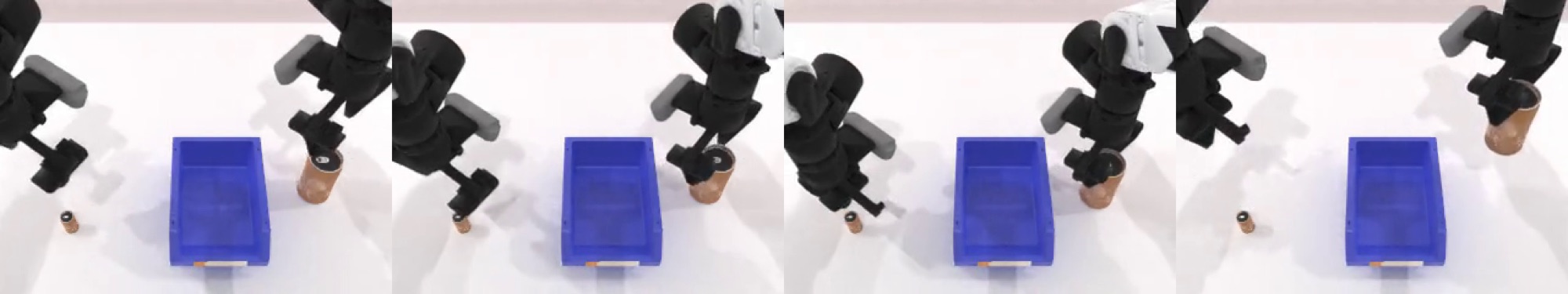} \\
    \footnotesize\textbf{(c) Premature completion, RoboCerebra.} ``Place salad dressing in study table.'' The bottle is still in the gripper. &
    \footnotesize\textbf{(d) Missed anomaly, WFB RoboTwin.} The left gripper rises empty. The small can stays on the table. \\[3pt]
    \includegraphics[width=\linewidth]{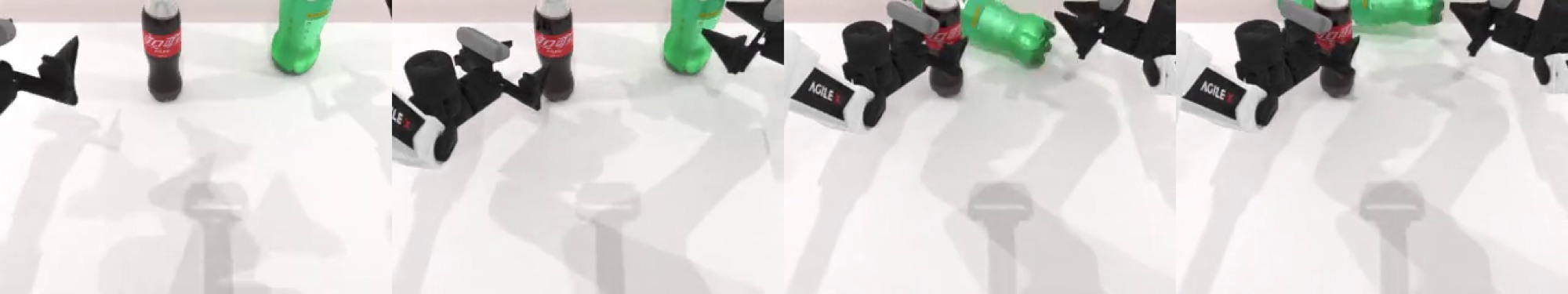} &
    \includegraphics[width=\linewidth]{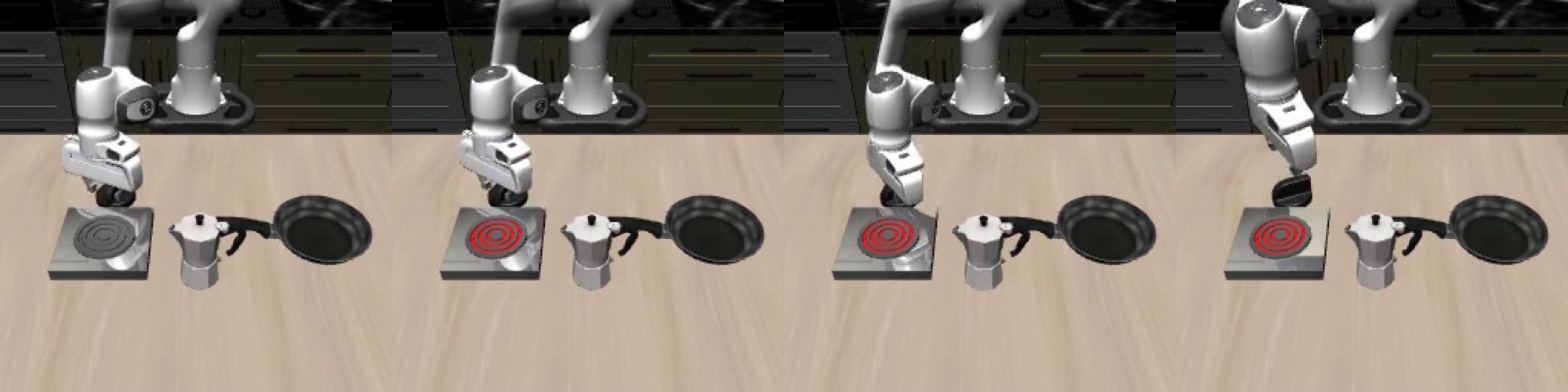} \\
    \footnotesize\textbf{(e) Missed anomaly, WFB RoboTwin.} The green bottle tips over beside the approaching gripper. &
    \footnotesize\textbf{(f) False alarm, WFB LIBERO.} The gripper presses the stove control. The heating ring turns red. \\
  \end{tabular}
  \caption{\textbf{Six examples from the reviewed errors.} Each strip shows four input frames in time order; anomaly strips show four of the eight frames, and subtask strips show one camera. The review uses all frames and cameras. Strip (c) is cropped for visibility. (a) and (b) are new videos from training sources; RoboCerebra, LIBERO, and WFB are not used in training, although other RoboTwin data are. None of the shown questions is used in training.}
  \label{fig:suppl-errors}
\end{figure*}

Fig.~\ref{fig:suppl-errors} illustrates six representative test errors made by \jev at the default 0.5 threshold across subtask completion and execution anomaly detection.
Missed completions typically involve subtle visual state changes or occluded contact---such as a small screw beneath a driver in E10K~(a) or a single hand releasing a book while the other continues supporting it in Ego4D~(b)---whereas premature completions often fire just before final placement or release completes~(c).
For execution anomalies, missed detections arise on subtle empty grasps of small objects~(d) or peripheral object tip-overs~(e), while false alarms can occur on normal visual state changes during routine manipulation, such as a stove ring lighting up when pressed~(f).

\subsection{Completion along subtask progress}\label{supp:progress}

\begin{figure}[t]
  \centering
  \includegraphics[width=\linewidth]{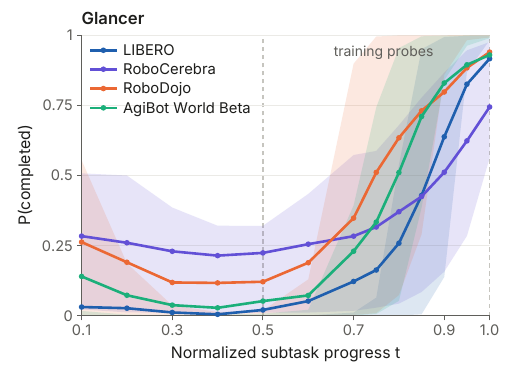}
  \caption{Mean probability of completion along normalized subtask progress. Shading shows the interquartile range. Dashed lines mark $t=0.5$ and $t=1.0$, the only points used in training.}
  \label{fig:suppl-progress}
\end{figure}

Because standard completion evaluation only queries each subtask at its midpoint ($t=0.5$) and annotated end ($t=1.0$), we additionally probe 805 held-out subtasks across 13 normalized progress points $t \in [0.1, 1.0]$ spanning two unseen sources (LIBERO, RoboCerebra) and two held-out splits (RoboDojo, AgiBot World Beta), using the same 4-frame (0.5\,s) input window.
As shown in Fig.~\ref{fig:suppl-progress}, predicted completion probability stays low through $t=0.5$ and rises smoothly toward segment end.
At $t=0.95$, \jev predicts completion on 64.4\%--90.2\% of segments despite all $t<1.0$ frames carrying negative labels.

A blind manual audit of 42 subtasks (7 picks and 7 placements each from LIBERO, RoboDojo, and AgiBot World Beta) shows that annotated segment ends often lag visible completion: all 42 are complete at $t=1.0$, yet 18/42 are already visibly complete by $t=0.95$.
Across the 479 labeled-negative queries ($t<1.0$), human auditing identifies 210 visibly incomplete, 49 already complete, and 220 boundary-uncertain frames; evaluating only the 210 visually incomplete frames reduces the premature-completion rate from 32.6\% (156/479) to 14.8\% (31/210).
Moreover, 20 of the 31 remaining premature predictions fall within 0.1 of segment length of the last human-verified incomplete frame (mostly right after grasp closure before lifting), likely because training uses only midpoint negatives.

\section{Agent experiments}\label{supp:agent}
All three closed-loop agent experiments in Sec.~\ref{sec:exp-agent} use the same \jev checkpoint zero-shot: CaP-X tests online execution-anomaly recovery, RoboDyna LoadTrain tests real-time subtask-completion timing under continuous physics, and LIBERO-10 tests hierarchical VLA subtask gating.
Within each experiment, the policy, brain, recovery mechanism, and success metric stay fixed across arms, isolating the effect of the online judge.

\subsection{Anomaly recovery with CaP-X}\label{supp:capx}

\paragraph{Task setup.}
We use the official non-privileged CaP-X configurations~\cite{fu2026capx} for stack and restack with a Franka Panda in Robosuite~\cite{zhu2020robosuite}.
Both tasks require placing the red cube on the green cube.
In restack, the green cube initially rests on the red cube.
GPT-6 Astra~\cite{openai_gpt6astra}, with medium reasoning effort, generates a Python program from the task text and API documentation.
This initial request contains no image.
The program calls the official perception and motion APIs.
These use SAM3 for segmentation, Contact-GraspNet for grasp proposals, and PyRoKi for inverse kinematics.
CaP-X and these tasks provide no training data for \jev.

\paragraph{Monitoring and recovery.}
The monitor first checks at 2\,s of simulated time and then every simulated second.
Each check receives the task goal and the last 1.75\,s of the external camera, as eight frames 0.25\,s apart.
The camera renders at $512\times512$ pixels; \jev resizes frames to $256\times256$, and Valen-4B uses its native image processor.
Simulation is paused during model calls.
A single anomaly probability above 0.8 triggers an alarm for \jev.
The threshold for Valen-4B is 0.5.

On an alarm, Astra receives the same frames, the original task and API dialogue, the current program with its execution position, and earlier recovery decisions.
Astra either resumes the suspended program or writes a full replacement program.
A replacement starts from the current physical state without resetting the environment.
Each episode allows at most five replacements.
Resuming does not consume this allowance.
After each review, the frame buffer is cleared and checks restart after 2\,s of simulated time.
After the fifth replacement, the current program runs without further intervention.

\begin{figure*}[t]
  \centering
  \includegraphics[width=\textwidth]{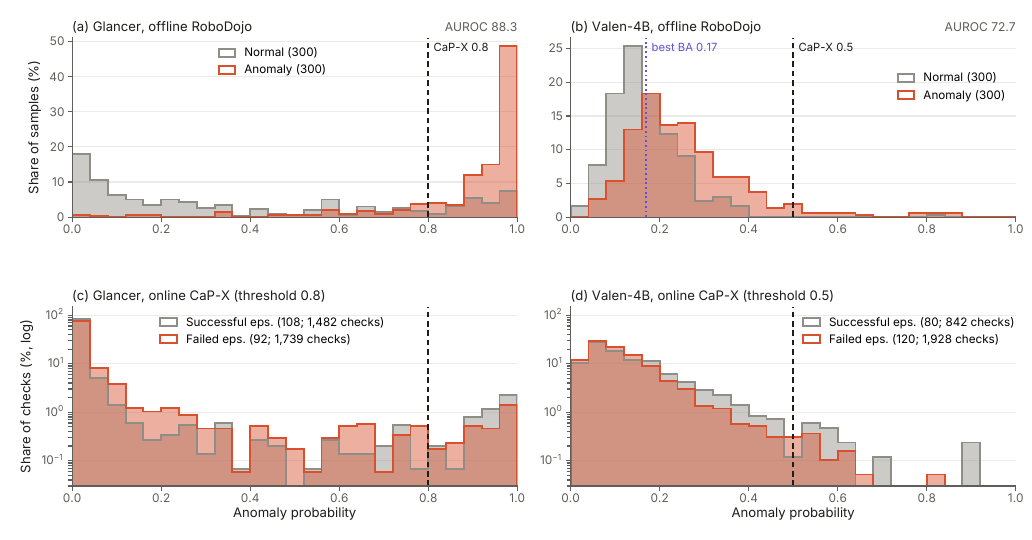}
  \caption{Anomaly scores of \jev and Valen-4B. (a, b) RoboDojo test set, 300 normal and 300 anomalous windows. (c, d) All monitor checks in CaP-X, grouped by the final outcome of the episode. The outcome is a proxy, not a label for each check, so these panels show the shape of the scores, not their accuracy. Dashed line: threshold used in CaP-X. Dotted line in (b): threshold with the best balanced accuracy of Valen-4B on RoboDojo. The bottom row uses a log scale.}
  \label{fig:sup-calib}
\end{figure*}

\paragraph{Outcome accounting and score distributions.}
Success follows CaP-X's task-completion predicate (Robosuite success for Stack; Restack additionally excludes configurations with both cubes in the air) over 100 valid episodes per arm with randomized object placement; algorithm/code exceptions count as failures, whereas infrastructure timeouts are rerun.
With Wilson 95\% confidence intervals, \jev lifts Stack success from 75\% $[65.7, 82.5]$ (open-loop) to 86\% $[77.9, 91.5]$ (38 total alarms across 23 episodes, 31 replans) and Restack from 0\% $[0.0, 3.7]$ to 22\% $[15.0, 31.1]$ (77 alarms across 38 episodes, 46 replans), compared with Valen-4B at threshold 0.5 (73\% $[63.6, 80.7]$, 12 alarms / 3 replans on Stack; 7\% $[3.4, 13.8]$, 21 alarms / 14 replans on Restack).
Because both models normalize probabilities over two options, threshold 0.5 corresponds to each model's own argmax answer, whereas \jev uses a stricter 0.8 threshold.
Running Valen-4B at 0.8 drops its success to 67/100 on Stack and 0/100 on Restack; we selected Valen-4B's 0.5 threshold on those rollouts as the lowest grid value triggering alarms on at most 15\% of successful episodes.
As shown in Fig.~\ref{fig:sup-calib} and Tab.~\ref{tab:sup-calib}, the two models output probabilities on very different scales: on RoboDojo, Valen-4B's median score is 0.23 on anomalous windows vs.\ 0.16 on normal ones (flagging only 5.0\% of anomalies at 0.5 and requiring thresholds of 0.10--0.17 to improve BA), whereas \jev outputs 0.96 vs.\ 0.25 and achieves substantially higher threshold-free AUROC on all three anomaly sets.

\begin{table}[t]
  \centering
  \caption{Balanced accuracy (\%) of the anomaly answer at several thresholds, and AUROC. Best: threshold with the highest balanced accuracy of Valen-4B, in parentheses. For Valen-4B, all best thresholds are below 0.5 and override the model's own answer.}
  \label{tab:sup-calib}
  \footnotesize
  \setlength{\tabcolsep}{3pt}
  \begin{tabular}{@{}lccc@{}}
    \toprule
     & RoboDojo & \shortstack{WFB\\RoboTwin} & \shortstack{WFB\\LIBERO} \\
    \midrule
    \jev, 0.5 & 79.2 & 83.3 & 84.3 \\
    \jev, 0.8 (CaP-X) & 81.2 & 78.7 & 84.6 \\
    Valen-4B, 0.5 (CaP-X) & 52.3 & 52.7 & 58.5 \\
    Valen-4B, best & 66.7 (0.17) & 62.8 (0.10) & 68.2 (0.17) \\
    \midrule
    AUROC, \jev & 88.3 & 90.5 & 92.2 \\
    AUROC, Valen-4B & 72.7 & 68.2 & 74.2 \\
    \bottomrule
  \end{tabular}
\end{table}

\subsection{Real-time dynamic manipulation (RoboDyna LoadTrain)}\label{supp:loadtrain}
We evaluate zero-shot closed-loop timing on the unseen RoboDyna~\cite{robodyna2026} \emph{LoadTrain} environment.
A UR5 arm holds a yellow marble above a moving toy train under continuous 250\,Hz real-time physics (never paused during model inference) with a 10\,Hz camera feed, and must release the marble into the passing red wagon within a single lap.
Each model receives the subtask query at the configured check frequency, and its release threshold is selected on 30 validation seeds under a $<1\%$ false-positive budget on pre-arrival frames; all results in Tab.~\ref{tab:loadtrain} are evaluated on 50 held-out test seeds.
\jev, Qwen3.5-4B, Qwen3.8-27B, and JEV-27B-VL are served via vLLM; Valen-4B and Robometer run their official implementations; GPT-6 Astra is queried periodically every 3\,s or 5\,s.
To isolate checking frequency from model accuracy and latency, we hold \jev's weights and 67\,ms p50 latency fixed while varying check rate across 10, 5, 2, and 1\,Hz for both $k{=}2$ consecutive confirmations and $k{=}1$ single-check triggers (Tab.~\ref{tab:loadtrain}).

\subsection{Hierarchical VLA gating on LIBERO-10}\label{supp:agentA}

\paragraph{Setup.}
We evaluate eight LIBERO-10 tasks~\cite{liu2023libero} (100 shared initial states per arm; Task~9 uses a dark-gray distractor mug variant).
A $\pi_{0.5}$ policy~\cite{pi05} (trained on LIBERO) executes each subtask while Qwen3.8-27B plans and reviews subtasks using the initial frame, four recent agentview and wrist-camera frames, and robot proprioception; \jev is evaluated zero-shot without LIBERO training data.
Execution runs with a 520-step budget and terminates immediately when the simulator's success signal fires (standard LIBERO evaluation).
We compare periodic brain checking every 1\,s (20 action steps), 3\,s, or 5\,s against \jev gating every 1\,s (threshold 0.5, calling the brain only on a positive completion flag; completion review and next-subtask planning share one brain request).

\paragraph{Results.}
Table~\ref{tab:agentA-simend} summarizes all four arms across all 100 episodes per arm.
All four arms achieve statistically indistinguishable success (89--93/100; \jev 90/100) with nearly identical episode lengths (283--290 steps).
Relative to 1\,s periodic checking, \jev reduces brain calls by 8.8 per episode (14.64 $\to$ 5.86), tokens by 62.9\% (46{,}895 $\to$ 17{,}415), and wall-clock time by 106\,s (259.2 $\to$ 153.3\,s), with \jev itself adding only 2.3\,s per episode (unaccelerated PyTorch server).
However, \jev roughly ties 3\,s and 5\,s checking in success, while 5\,s checking uses fewer brain calls (3.53 vs.\ 5.86) and less time (112.8 vs.\ 153.3\,s), as $\pi_{0.5}$ completes LIBERO-10 tasks in nearly identical step counts (283--290 steps) regardless of subgoal update frequency, suggesting that the policy relies little on timely subgoal switches on these tasks.

\begin{table}[t]
  \centering
  \caption{\textbf{Hierarchical VLA gating on LIBERO-10} (100 episodes per arm, simulator-success termination, wrist-camera and proprioceptive brain context).}
  \label{tab:agentA-simend}
  \scriptsize
  \setlength{\tabcolsep}{2.5pt}
  \resizebox{\columnwidth}{!}{\begin{tabular}{@{}lrrrrr@{}}
    \toprule
    Arm & Success & Brain calls & Tokens & Time (s) & Steps \\
    \midrule
    Brain every 1\,s & 93/100 & 14.64 & 46{,}895 & 259.2 & 283.1 \\
    Brain every 3\,s & 89/100 & 5.47 & 15{,}984 & 144.2 & 289.9 \\
    Brain every 5\,s & 91/100 & 3.53 & 9{,}718 & 112.8 & 287.5 \\
    \jev gating (1\,s) & 90/100 & 5.86 & 17{,}415 & 153.3 & 287.0 \\
    \bottomrule
  \end{tabular}}
\end{table}

\subsection{Query prompt templates}\label{supp:prompts}
Below we provide the two unified query templates used by \jev and decision-model baselines across our offline benchmarks and closed-loop experiments.

\paragraph{Subtask completion query.}
Subtask instructions are inserted in third-person form; an empty history is replaced by ``No earlier recorded subtasks in the provided episode.'' In offline benchmarks, option order is randomized per question.
\begingroup
\fontsize{6}{7}\selectfont
\setlength{\topsep}{2pt}\setlength{\partopsep}{0pt}
\par\needspace{15\baselineskip}
\begin{lstlisting}[]
Recent history (-1.500 s): <image>
Recent history (-1.000 s): <image>
Recent history (-0.500 s): <image>
Current image: <image>

[kind] choice
[question] Overall task: <task>
Previously executed subtasks (recorded order):
<numbered_previous_subtasks>
Queried subtask: <subtask>
Has this subtask been completed as of the
current image?
[options]
A) Not yet completed
B) Completed
Return only the option letter.
[decision]:
\end{lstlisting}
\endgroup

\paragraph{Execution anomaly query.}
Seven historical frames (\texttt{k=1,...,7}, spaced 0.25\,s apart) precede the current image.
\begingroup
\fontsize{6}{7}\selectfont
\setlength{\topsep}{2pt}\setlength{\partopsep}{0pt}
\par\needspace{14\baselineskip}
\begin{lstlisting}[]
Recent history <k>: <image>
Current image: <image>

[kind] choice
[question] Robot task: <task_goal>
The images show seven recent observations
followed by the current observation.
Is there visible evidence of an execution
anomaly at the current observation?
An unfinished task alone does not imply an
anomaly.
[options]
A) Visible execution anomaly
B) No visible execution anomaly
Return only the option letter.
[decision]:
\end{lstlisting}
\endgroup

\section{Release and licenses}\label{supp:release}

We will release our training, evaluation, and accelerated inference code, the \jev weights, and our failure dataset (collected RoboTwin~2.0 and RoboCasa rollouts with event labels, together with RoboDojo event annotations).
Derived data keep their upstream licenses; for RoboDojo rollouts, we release sample IDs and official source references without re-hosting raw videos.
Models trained on these data inherit their noncommercial terms.

\paragraph{Models and annotation.}
Qwen3.5-4B, Qwen3.8-27B, JEV-27B-VL, Valen-4B, and Robometer are under Apache-2.0; $\pi_0$, $\pi_{0.5}$, X-VLA, and Fast-WAM are under Apache-2.0 or MIT (the $\pi$ policies also carry Gemma terms).
Event labels were generated with GPT-6.1 Terra via the \mbox{OpenAI} API under its terms of service.

%% file: main.bib
@inproceedings{ahn2022saycan,
  author = {Ichter, Brian and Brohan, Anthony and Chebotar, Yevgen and others},
  title = {Do As I Can, Not As I Say: Grounding Language in Robotic Affordances},
  booktitle = {Proceedings of The 6th Conference on Robot Learning},
  year = {2023},
  series = {Proceedings of Machine Learning Research},
  volume = {205},
  url = {https://proceedings.mlr.press/v205/ichter23a.html}
}

@inproceedings{huang2022innermonologue,
  author = {Huang, Wenlong and Xia, Fei and Xiao, Ted and others},
  title = {Inner Monologue: Embodied Reasoning through Planning with Language Models},
  booktitle = {Proceedings of The 6th Conference on Robot Learning},
  year = {2023},
  series = {Proceedings of Machine Learning Research},
  volume = {205},
  url = {https://proceedings.mlr.press/v205/huang23c.html}
}

@inproceedings{liang2023codeaspolicies,
  author = {Liang, Jacky and Huang, Wenlong and Xia, Fei and Xu, Peng and Hausman, Karol and Ichter, Brian and Florence, Pete and Zeng, Andy},
  title = {Code as Policies: Language Model Programs for Embodied Control},
  booktitle = {2023 IEEE International Conference on Robotics and Automation (ICRA)},
  year = {2023},
  doi = {10.1109/ICRA48891.2023.10160591}
}

@inproceedings{brohan2023rt2,
  author = {Zitkovich, Brianna and Yu, Tianhe and Xu, Sichun and others},
  title = {{RT-2}: Vision-Language-Action Models Transfer Web Knowledge to Robotic Control},
  booktitle = {Proceedings of The 7th Conference on Robot Learning},
  year = {2023},
  series = {Proceedings of Machine Learning Research},
  volume = {229},
  url = {https://proceedings.mlr.press/v229/zitkovich23a.html}
}

@inproceedings{kim2024openvla,
  author = {Kim, Moo Jin and Pertsch, Karl and Karamcheti, Siddharth and others},
  title = {{OpenVLA}: An Open-Source Vision-Language-Action Model},
  booktitle = {Proceedings of The 8th Conference on Robot Learning},
  year = {2025},
  series = {Proceedings of Machine Learning Research},
  volume = {270},
  url = {https://proceedings.mlr.press/v270/kim25c.html}
}

@inproceedings{black2024pi0,
  author = {Black, Kevin and Brown, Noah and Driess, Danny and others},
  title = {{$\pi_0$}: A Vision-Language-Action Flow Model for General Robot Control},
  booktitle = {Proceedings of Robotics: Science and Systems},
  year = {2025},
  doi = {10.15607/RSS.2025.XXI.010},
  url = {https://www.roboticsproceedings.org/rss21/p010.html}
}

@inproceedings{shi2025hirobot,
  author = {Shi, Lucy Xiaoyang and Ichter, Brian and Equi, Michael Robert and others},
  title = {Hi Robot: Open-Ended Instruction Following with Hierarchical Vision-Language-Action Models},
  booktitle = {Proceedings of the 42nd International Conference on Machine Learning},
  year = {2025},
  series = {Proceedings of Machine Learning Research},
  volume = {267},
  url = {https://proceedings.mlr.press/v267/shi25d.html}
}

@article{tan2025roboos,
  author = {Tan, Huajie and Hao, Xiaoshuai and Chi, Cheng and others},
  title = {{RoboOS}: A Hierarchical Embodied Framework for Cross-Embodiment and Multi-Agent Collaboration},
  journal = {arXiv preprint arXiv:2505.03673},
  year = {2025},
  url = {https://arxiv.org/abs/2505.03673}
}

@inproceedings{li2026roboclaw,
  author = {Li, Ruiying and Zhou, Yunlang and Zhu, Yuyao and others},
  title = {{RoboClaw}: An Agentic Framework for Scalable Long-Horizon Robotic Tasks},
  booktitle = {Computer Vision -- ECCV 2026},
  year = {2026},
  series = {Lecture Notes in Computer Science},
  volume = {17004},
  publisher = {Springer},
  doi = {10.1007/978-3-032-36987-1_17}
}

@inproceedings{du2023successvqa,
  author = {Du, Yuqing and Konyushkova, Ksenia and Denil, Misha and Raju, Akhil and Landon, Jessica and Hill, Felix and de Freitas, Nando and Cabi, Serkan},
  title = {Vision-Language Models as Success Detectors},
  booktitle = {Proceedings of The 2nd Conference on Lifelong Learning Agents},
  year = {2023},
  series = {Proceedings of Machine Learning Research},
  volume = {232},
  url = {https://proceedings.mlr.press/v232/du23b.html}
}

@inproceedings{ma2024gvl,
  author = {Ma, Yecheng Jason and Hejna, Joey and Fu, Chuyuan and others},
  title = {Vision Language Models are In-Context Value Learners},
  booktitle = {International Conference on Learning Representations},
  year = {2025},
  url = {https://proceedings.iclr.cc/paper_files/paper/2025/hash/54854cf15a24fff9f5134a8641136fe4-Abstract-Conference.html}
}

@inproceedings{rocamonde2024vlmrm,
  author = {Rocamonde, Juan and Montesinos, Victoriano and Nava, Elvis and Perez, Ethan and Lindner, David},
  title = {Vision-Language Models are Zero-Shot Reward Models for Reinforcement Learning},
  booktitle = {International Conference on Learning Representations},
  year = {2024},
  url = {https://proceedings.iclr.cc/paper_files/paper/2024/hash/7a7f6cc5dc2a84fb4edf0feb8e5cfd50-Abstract-Conference.html}
}

@inproceedings{liu2023reflect,
  author = {Liu, Zeyi and Bahety, Arpit and Song, Shuran},
  title = {{REFLECT}: Summarizing Robot Experiences for Failure Explanation and Correction},
  booktitle = {Proceedings of The 7th Conference on Robot Learning},
  year = {2023},
  series = {Proceedings of Machine Learning Research},
  volume = {229},
  url = {https://proceedings.mlr.press/v229/liu23g.html}
}

@inproceedings{duan2024aha,
  author = {Duan, Jiafei and Pumacay, Wilbert and Kumar, Nishanth and Wang, Yi Ru and Tian, Shulin and Yuan, Wentao and Krishna, Ranjay and Fox, Dieter and Mandlekar, Ajay and Guo, Yijie},
  title = {{AHA}: A Vision-Language-Model for Detecting and Reasoning Over Failures in Robotic Manipulation},
  booktitle = {International Conference on Learning Representations},
  year = {2025},
  url = {https://proceedings.iclr.cc/paper_files/paper/2025/hash/70a06501001e1820fd1eb9ee821302d2-Abstract-Conference.html}
}

@inproceedings{agia2024sentinel,
  author = {Agia, Christopher and Sinha, Rohan and Yang, Jingyun and Cao, Ziang and Antonova, Rika and Pavone, Marco and Bohg, Jeannette},
  title = {Unpacking Failure Modes of Generative Policies: Runtime Monitoring of Consistency and Progress},
  booktitle = {Proceedings of The 8th Conference on Robot Learning},
  year = {2025},
  series = {Proceedings of Machine Learning Research},
  volume = {270},
  url = {https://proceedings.mlr.press/v270/agia25a.html}
}

@inproceedings{gu2025safe,
  author = {Gu, Qiao and Ju, Yuanliang and Sun, Shengxiang and Gilitschenski, Igor and Nishimura, Haruki and Itkina, Masha and Shkurti, Florian},
  title = {{SAFE}: Multitask Failure Detection for Vision-Language-Action Models},
  booktitle = {Advances in Neural Information Processing Systems},
  volume = {38},
  year = {2025},
  url = {https://papers.neurips.cc/paper_files/paper/2025/hash/392d0d05e2f514063e6ce6f8b370834c-Abstract-Conference.html}
}

@article{lu2025robofac,
  author = {Ye, Zewei and Lu, Weifeng and Ye, Minghao and Lin, Tao and Yang, Shuo and Yan, Junchi and Zhao, Bo},
  title = {{RoboFAC}: A Comprehensive Framework for Robotic Failure Analysis and Correction},
  journal = {arXiv preprint arXiv:2505.12224},
  year = {2025},
  url = {https://arxiv.org/abs/2505.12224v5}
}

@article{dura2026robovad,
  author = {Dura, Alexandru-Bogdan and Balmus, Sebastian and Ionescu, Radu Tudor},
  title = {{RoboVAD}: A Large Cross-Domain Evaluation Benchmark for Anomaly Detection in Robotic Arm Manipulation Videos},
  journal = {arXiv preprint arXiv:2609.17843},
  year = {2026},
  url = {https://arxiv.org/abs/2609.17843v1}
}

@inproceedings{zhou2025codeasmonitor,
  author = {Zhou, Enshen and Su, Qi and Chi, Cheng and Zhang, Zhizheng and Wang, Zhongyuan and Huang, Tiejun and Sheng, Lu and Wang, He},
  title = {Code-as-Monitor: Constraint-aware Visual Programming for Reactive and Proactive Robotic Failure Detection},
  booktitle = {Proceedings of the IEEE/CVF Conference on Computer Vision and Pattern Recognition (CVPR)},
  year = {2025},
  doi = {10.1109/CVPR52734.2025.00649}
}

@inproceedings{roemer2025fiper,
  author = {R{\"o}mer, Ralf and Kobras, Adrian and Worbis, Luca and Schoellig, Angela},
  title = {Failure Prediction at Runtime for Generative Robot Policies},
  booktitle = {Advances in Neural Information Processing Systems},
  volume = {38},
  year = {2025},
  url = {https://papers.neurips.cc/paper_files/paper/2025/hash/0b7cb3b8cc44e652761245537027db44-Abstract-Conference.html}
}

@inproceedings{ji2025robobrain,
  author = {Ji, Yuheng and Tan, Huajie and Shi, Jiayu and others},
  title = {{RoboBrain}: A Unified Brain Model for Robotic Manipulation from Abstract to Concrete},
  booktitle = {Proceedings of the IEEE/CVF Conference on Computer Vision and Pattern Recognition (CVPR)},
  year = {2025},
  url = {https://openaccess.thecvf.com/content/CVPR2025/html/Ji_RoboBrain_A_Unified_Brain_Model_for_Robotic_Manipulation_from_Abstract_CVPR_2025_paper.html}
}

@article{nvidia2025cosmosreason1,
  author = {{NVIDIA} and Azzolini, Alisson and Bai, Junjie and others},
  title = {{Cosmos-Reason1}: From Physical Common Sense To Embodied Reasoning},
  journal = {arXiv preprint arXiv:2503.15558},
  year = {2025},
  url = {https://arxiv.org/abs/2503.15558}
}

@misc{qwen35,
  author = {{Qwen Team}},
  title = {{Qwen3.5}: Towards Native Multimodal Agents},
  month = feb,
  year = {2026},
  url = {https://qwen.ai/blog?id=qwen3.5}
}

@inproceedings{hu2022lora,
  author = {Hu, Edward J. and Shen, Yelong and Wallis, Phillip and Allen-Zhu, Zeyuan and Li, Yuanzhi and Wang, Shean and Wang, Lu and Chen, Weizhu},
  title = {{LoRA}: Low-Rank Adaptation of Large Language Models},
  booktitle = {International Conference on Learning Representations},
  year = {2022},
  url = {https://openreview.net/forum?id=nZeVKeeFYf9}
}

@misc{openai_gpt6astra,
  author = {{OpenAI}},
  title = {{GPT-6 Astra}},
  howpublished = {OpenAI API model documentation},
  year = {2026},
  url = {https://developers.openai.com/api/docs/models/gpt-6-astra},
  note = {Accessed: 2026-11-10}
}

@inproceedings{agibotworld2025,
  author = {Bu, Qingwen and Cai, Jisong and Chen, Li and others},
  title = {{AgiBot World Colosseo}: A Large-Scale Manipulation Platform for Scalable and Intelligent Embodied Systems},
  booktitle = {2025 IEEE/RSJ International Conference on Intelligent Robots and Systems (IROS)},
  year = {2025},
  url = {https://github.com/OpenDriveLab/AgiBot-World/blob/main/README.md}
}

@article{ebench,
  author = {Gao, Ning and Zheng, Jinliang and Gao, Xing and others},
  title = {{EBench}: Elemental Diagnosis of Generalist Mobile Manipulation Policies},
  journal = {arXiv preprint arXiv:2606.18239},
  year = {2026},
  url = {https://arxiv.org/abs/2606.18239}
}

@inproceedings{galaxea2025,
  author = {Jiang, Tao and Yuan, Tianyuan and Liu, Yicheng and Lu, Chenhao and Cui, Jianning and Liu, Xiao and Cheng, Shuiqi and Gao, Jiyang and Xu, Huazhe and Zhao, Hang},
  title = {Galaxea Open-World Dataset and {G0} Dual-System {VLA} Model},
  booktitle = {2026 IEEE International Conference on Robotics and Automation (ICRA)},
  year = {2026},
  url = {https://dblp.org/rec/conf/icra/JiangYLLCLCGXZ26}
}

@inproceedings{interndataa1,
  author = {Tian, Yang and Yang, Yuyin and Xie, Yiman and others},
  title = {{InternData-A1}: Pioneering High-Fidelity Synthetic Data for Pre-training Generalist Policy},
  booktitle = {Proceedings of the IEEE/CVF Conference on Computer Vision and Pattern Recognition (CVPR)},
  year = {2026},
  url = {https://openaccess.thecvf.com/content/CVPR2026/html/Tian_InternData-A1_Pioneering_High-Fidelity_Synthetic_Data_for_Pre-training_Generalist_Policy_CVPR_2026_paper.html}
}

@inproceedings{fang2024rh20t,
  author = {Fang, Haoshu and Fang, Hongjie and Tang, Zhenyu and Liu, Jirong and Wang, Chenxi and Wang, Junbo and Zhu, Haoyi and Lu, Cewu},
  title = {{RH20T}: A Comprehensive Robotic Dataset for Learning Diverse Skills in One-Shot},
  booktitle = {2024 IEEE International Conference on Robotics and Automation (ICRA)},
  year = {2024},
  doi = {10.1109/ICRA57147.2024.10611615}
}

@inproceedings{nasiriany2024robocasa,
  author = {Nasiriany, Soroush and Maddukuri, Abhiram and Zhang, Lance and Parikh, Adeet and Lo, Aaron and Joshi, Abhishek and Mandlekar, Ajay and Zhu, Yuke},
  title = {{RoboCasa}: Large-Scale Simulation of Household Tasks for Generalist Robots},
  booktitle = {Proceedings of Robotics: Science and Systems},
  year = {2024},
  url = {https://www.roboticsproceedings.org/rss20/p050.html}
}

@article{robodojo,
  author = {Chen, Tianxing and Chen, Yue and Li, Zixuan and others},
  title = {{RoboDojo}: A Unified Sim-and-Real Benchmark for Comprehensive Evaluation of Generalist Robot Manipulation Policies},
  journal = {arXiv preprint arXiv:2607.04434},
  year = {2026},
  url = {https://arxiv.org/abs/2607.04434}
}

@inproceedings{chen2025robotwin2,
  author = {Chen, Tianxing and Chen, Zanxin and Chen, Baijun and others},
  title = {{RoboTwin 2.0}: A Scalable Data Generator and Benchmark with Strong Domain Randomization for Robust Bimanual Robotic Manipulation},
  booktitle = {Proceedings of the 43rd International Conference on Machine Learning},
  year = {2026},
  series = {Proceedings of Machine Learning Research},
  volume = {306},
  url = {https://proceedings.mlr.press/v306/chen26j.html}
}

@inproceedings{grauman2022ego4d,
  author = {Grauman, Kristen and Westbury, Andrew and Byrne, Eugene and others},
  title = {{Ego4D}: Around the World in 3,000 Hours of Egocentric Video},
  booktitle = {Proceedings of the IEEE/CVF Conference on Computer Vision and Pattern Recognition (CVPR)},
  year = {2022},
  doi = {10.1109/CVPR52688.2022.01842}
}

@misc{e10k,
  author = {{Build AI}},
  title = {Egocentric-10K},
  year = {2025},
  howpublished = {Hugging Face Datasets},
  url = {https://huggingface.co/datasets/builddotai/Egocentric-10K}
}

@inproceedings{liu2023libero,
  author = {Liu, Bo and Zhu, Yifeng and Gao, Chongkai and Feng, Yihao and Liu, Qiang and Zhu, Yuke and Stone, Peter},
  title = {{LIBERO}: Benchmarking Knowledge Transfer for Lifelong Robot Learning},
  booktitle = {Advances in Neural Information Processing Systems},
  volume = {36},
  year = {2023},
  url = {https://proceedings.nips.cc/paper_files/paper/2023/hash/8c3c666820ea055a77726d66fc7d447f-Abstract-Datasets_and_Benchmarks.html}
}

@inproceedings{robocerebra2025,
  author = {Han, Songhao and Qiu, Boxiang and Liao, Yue and Huang, Siyuan and Gao, Chen and Yan, Shuicheng and Liu, Si},
  title = {{RoboCerebra}: A Large-scale Benchmark for Long-horizon Robotic Manipulation Evaluation},
  booktitle = {Advances in Neural Information Processing Systems},
  volume = {38},
  year = {2025},
  url = {https://papers.neurips.cc/paper_files/paper/2025/hash/aed3899aa23ae06868aeb2e2a856485d-Abstract-Datasets_and_Benchmarks_Track.html}
}

@inproceedings{zhou2025roborefer,
  author = {Zhou, Enshen and An, Jingkun and Chi, Cheng and others},
  title = {{RoboRefer}: Towards Spatial Referring with Reasoning in Vision-Language Models for Robotics},
  booktitle = {Advances in Neural Information Processing Systems},
  volume = {38},
  year = {2025},
  url = {https://papers.neurips.cc/paper_files/paper/2025/hash/29416b66c2149872b9d1415a3fd2c5e0-Abstract-Conference.html}
}

@inproceedings{ray2024sat,
  author = {Ray, Arijit and Duan, Jiafei and Brown, Ellis and others},
  title = {{SAT}: Dynamic Spatial Aptitude Training for Multimodal Language Models},
  booktitle = {Conference on Language Modeling},
  year = {2025},
  url = {https://openreview.net/forum?id=DW8U8ZWa1U}
}

@inproceedings{yang2025thinking,
  author = {Yang, Jihan and Yang, Shusheng and Gupta, Anjali W. and Han, Rilyn and Fei-Fei, Li and Xie, Saining},
  title = {Thinking in Space: How Multimodal Large Language Models See, Remember, and Recall Spaces},
  booktitle = {Proceedings of the IEEE/CVF Conference on Computer Vision and Pattern Recognition (CVPR)},
  year = {2025},
  url = {https://dblp.org/rec/conf/cvpr/YangYGH0X25}
}

@inproceedings{sensenovasi,
  author = {Cai, Zhongang and Wang, Ruisi and Gu, Chenyang and others},
  title = {Scaling Spatial Intelligence with Multimodal Foundation Models},
  booktitle = {Proceedings of the IEEE/CVF Conference on Computer Vision and Pattern Recognition (CVPR)},
  year = {2026},
  url = {https://openaccess.thecvf.com/content/CVPR2026/html/Cai_Scaling_Spatial_Intelligence_with_Multimodal_Foundation_Models_CVPR_2026_paper.html}
}

@inproceedings{vst,
  author = {Yang, Rui and Zhu, Ziyu and Li, Yanwei and others},
  title = {Visual Spatial Tuning},
  booktitle = {Computer Vision -- ECCV 2026},
  year = {2026},
  series = {Lecture Notes in Computer Science},
  volume = {17002},
  publisher = {Springer},
  doi = {10.1007/978-3-032-36969-7_11}
}

@inproceedings{yi2020clevrer,
  author = {Yi, Kexin and Gan, Chuang and Li, Yunzhu and Kohli, Pushmeet and Wu, Jiajun and Torralba, Antonio and Tenenbaum, Joshua B.},
  title = {{CLEVRER}: Collision Events for Video Representation and Reasoning},
  booktitle = {International Conference on Learning Representations},
  year = {2020},
  url = {https://openreview.net/forum?id=HkxYzANYDB}
}

@inproceedings{baradel2020cophy,
  author = {Baradel, Fabien and Neverova, Natalia and Mille, Julien and Mori, Greg and Wolf, Christian},
  title = {{CoPhy}: Counterfactual Learning of Physical Dynamics},
  booktitle = {International Conference on Learning Representations},
  year = {2020},
  url = {https://openreview.net/forum?id=SkeyppEFvS}
}

@inproceedings{patel2022cripp,
  author = {Patel, Maitreya and Gokhale, Tejas and Baral, Chitta and Yang, Yezhou},
  title = {{CRIPP-VQA}: Counterfactual Reasoning about Implicit Physical Properties via Video Question Answering},
  booktitle = {Proceedings of the 2022 Conference on Empirical Methods in Natural Language Processing},
  year = {2022},
  publisher = {Association for Computational Linguistics},
  doi = {10.18653/v1/2022.emnlp-main.670},
  url = {https://aclanthology.org/2022.emnlp-main.670/}
}

@inproceedings{ates2022craft,
  author = {Ates, Tayfun and Ate{\c{s}}o{\u{g}}lu, M. and Yi{\u{g}}it, {\c{C}}a{\u{g}}atay and Kesen, Ilker and Kobas, Mert and Erdem, Erkut and Erdem, Aykut and Goksun, Tilbe and Yuret, Deniz},
  title = {{CRAFT}: A Benchmark for Causal Reasoning About Forces and in{T}eractions},
  booktitle = {Findings of the Association for Computational Linguistics: ACL 2022},
  year = {2022},
  publisher = {Association for Computational Linguistics},
  doi = {10.18653/v1/2022.findings-acl.205},
  url = {https://aclanthology.org/2022.findings-acl.205/}
}

@inproceedings{zheng2024contphy,
  author = {Zheng, Zhicheng and Yan, Xin and Chen, Zhenfang and Wang, Jingzhou and Lim, Qin Zhi Eddie and Tenenbaum, Joshua B. and Gan, Chuang},
  title = {{ContPhy}: Continuum Physical Concept Learning and Reasoning from Videos},
  booktitle = {Proceedings of the 41st International Conference on Machine Learning},
  year = {2024},
  series = {Proceedings of Machine Learning Research},
  volume = {235},
  url = {https://proceedings.mlr.press/v235/zheng24l.html}
}

@inproceedings{li2022causalvidqa,
  author = {Li, Jiangtong and Niu, Li and Zhang, Liqing},
  title = {From Representation to Reasoning: Towards Both Evidence and Commonsense Reasoning for Video Question-Answering},
  booktitle = {Proceedings of the IEEE/CVF Conference on Computer Vision and Pattern Recognition (CVPR)},
  year = {2022},
  url = {https://dblp.org/rec/conf/cvpr/Li0022.html}
}

@article{zhu2026videojev,
  author  = {Zhu, Yuhan and Zeng, Xiangyu and Si, Qingyi and Yang, Chenxu and Li, Yifei and Qin, Luozheng and Zhou, Junhao and Yao, Dingyu and Zhang, Jun and Qin, Chuanyu and Zhang, Zhiqiu and Yang, Yuandong and Xu, Yuqi and Zhang, Tianyu and Guo, Hongcheng and Wang, Jiaqi and Duan, Nan and Wang, Limin},
  title   = {{VideoJev}: System One Model for Video Understanding and Interaction},
  journal = {arXiv preprint arXiv:2610.18615},
  year    = {2026},
  url     = {https://arxiv.org/abs/2610.18615}
}

@article{pacaud2025guardian,
  author  = {Pacaud, Paul and Garcia, Ricardo and Chen, Shizhe and Schmid, Cordelia},
  title   = {{Guardian}: Detecting Robotic Manipulation Failures with Vision-Language Models},
  journal = {arXiv preprint arXiv:2512.01946},
  year    = {2025}
}

@article{ajith2026robomonitor,
  author  = {Ajith, Abhiroop and Narayanan, Gokul and Coelho, Kyle and Zhao, Tingji and Shahapurkar, Yash and Zhu, Brian and Erdogan, Melih and Krubasik, Ted and Chamzas, Constantinos and Solowjow, Eugen},
  title   = {{RoboMonitor}: Label-Efficient Runtime Monitoring of Robot Task Execution via Predictive Representation Learning},
  journal = {arXiv preprint arXiv:2609.30715},
  year    = {2026}
}

@inproceedings{liang2026robometer,
  author    = {Liang, Anthony and Korkmaz, Yigit and Zhang, Jiahui and Hwang, Minyoung and Anwar, Abrar and Kaushik, Sidhant and Shah, Aditya and Huang, Alex S. and Zettlemoyer, Luke and Fox, Dieter and Xiang, Yu and Li, Anqi and Bobu, Andreea and Gupta, Abhishek and Tu, Stephen and Biyik, Erdem and Zhang, Jesse},
  title     = {{Robometer}: Scaling General-Purpose Robotic Reward Models via Trajectory Comparisons},
  booktitle = {Proceedings of Robotics: Science and Systems (RSS)},
  year      = {2026},
  doi       = {10.15607/RSS.2026.XXII.140}
}

@article{yang2025agenticrobot,
  author  = {Yang, Zhejian and Chen, Yongchao and Zhou, Xueyang and Yan, Jiangyue and Song, Dingjie and Liu, Yinuo and Li, Yuting and Zhang, Yu and Zhou, Pan and Chen, Hechang and Sun, Lichao},
  title   = {{Agentic Robot}: A Brain-Inspired Framework for Vision-Language-Action Models in Embodied Agents},
  journal = {arXiv preprint arXiv:2505.23450},
  year    = {2025}
}

@article{pi05,
  author = {{Physical Intelligence} and Black, Kevin and Brown, Noah and others},
  title = {{$\pi_{0.5}$}: a Vision-Language-Action Model with Open-World Generalization},
  journal = {arXiv preprint arXiv:2504.16054},
  year = {2025}
}

@article{zheng2025xvla,
  author = {Zheng, Jinliang and Li, Jianxiong and Wang, Zhihao and others},
  title = {{X-VLA}: Soft-Prompted Transformer as Scalable Cross-Embodiment Vision-Language-Action Model},
  journal = {arXiv preprint arXiv:2510.10274},
  year = {2025}
}

@article{yuan2026fastwam,
  author = {Yuan, Tianyuan and Dong, Zibin and Liu, Yicheng and Zhao, Hang},
  title = {{Fast-WAM}: Do World Action Models Need Test-time Future Imagination?},
  journal = {arXiv preprint arXiv:2603.16666},
  year = {2026}
}

@misc{sargedev2026jevdistill,
  author       = {{SargeDev} and others},
  title        = {{Jev Distill Corpus v3}},
  howpublished = {Hugging Face Datasets},
  year         = {2026},
  note         = {\url{https://huggingface.co/datasets/SargeDev/jev-distill-corpus-v3}}
}

@article{zhou2026gptgear,
  author  = {Zhou, Youwei and Hou, Bohan and Fu, Yankai and Lyu, Yaoxu and Ye, Yifan and Shan, Shilin and Guo, Chen and Liu, Jiaming and He, Ran and Shan, Caifeng and Zhang, Shanghang and Yang, Jianfei and Lu, Zhihe},
  title   = {Large Multimodal Models for Direct Robot Control: {GPT-6} as a Beginning},
  journal = {arXiv preprint arXiv:2610.28259},
  year    = {2026}
}

@misc{yang2026astranomy,
  author       = {Yang, Jenai Xuning and Khetan, Ashna and Zhang, Shun},
  title        = {{Astranomy}: An Empirical Study of {GPT-6 Astra} as a Native Robot Policy},
  howpublished = {NVIDIA Research},
  year         = {2026},
  note         = {\url{https://research.nvidia.com/labs/srl/projects/astranomy/}}
}

@misc{almeida2026jev,
  author       = {Almeida, Diogo},
  title        = {Introducing System One Models \& {Jev}},
  howpublished = {TypeSafe AI},
  year         = {2026},
  note         = {\url{https://typesafe.ai/blog/introducing-system-one-models-and-jev}}
}

@misc{autotrust2026jev27bvl,
  author       = {{AutoTrust AI Lab}},
  title        = {{AutoTrust-Decider-Pro-Vision-27B} ({JEV-27B-VL})},
  howpublished = {Hugging Face model card},
  year         = {2026},
  note         = {\url{https://huggingface.co/autotrust/AutoTrust-Decider-Pro-Vision-27B}}
}

@misc{valen2026,
  author       = {{Valen Team}},
  title        = {{Valen}},
  howpublished = {GitHub repository},
  year         = {2026},
  note         = {\url{https://github.com/Valen-Team/Valen}}
}

@misc{google2026decisions,
  author       = {{Google}},
  title        = {Getting Started with Discriminative Models ({Jev}/{Gemini Decisions})},
  howpublished = {Google Codelabs},
  year         = {2026},
  note         = {\url{https://codelabs.developers.google.com/codelabs/discriminative-models}}
}

@misc{openai2026decision,
  author       = {{OpenAI}},
  title        = {Decisions},
  howpublished = {OpenAI API documentation},
  year         = {2026},
  note         = {\url{https://developers.openai.com/api/docs/guides/decisions}}
}

@misc{zhang2026worldfailbench,
  author = {Zhang, Zheng and Tang, Xiaoyang and Cheng, Shuaiqi and Huang, Jiakai and Wu, Zhongbo and Zhang, Ziyi and Si, Yuan and Liu, Zeyu and Gao, Weibo and Liu, Shunyu and You, Shan and Wang, Fei and Wang, Xiaogang and Tao, Dacheng},
  title = {{WorldFailBench}: Do World Models Understand Policy Failures?},
  howpublished = {arXiv:2610.33565},
  year = {2026},
  url = {https://arxiv.org/abs/2610.33565}
}

@misc{qwen38,
  author = {{Qwen Team}},
  title = {{Qwen3.8-27B}},
  howpublished = {Hugging Face model card},
  month = aug,
  year = {2026},
  url = {https://huggingface.co/Qwen/Qwen3.8-27B}
}

@misc{openai_gpt61terra,
  author = {{OpenAI}},
  title = {Addendum to {GPT-6 Astra} System Card: {GPT-6.1 Terra}},
  howpublished = {OpenAI Deployment Safety Hub},
  month = oct,
  year = {2026},
  url = {https://deploymentsafety.openai.com/gpt-6-1-terra}
}

@inproceedings{tong2024cambrian1,
  author = {Tong, Shengbang and Brown, Ellis and Wu, Penghao and Woo, Sanghyun and Middepogu, Manoj and Akula, Sai Charitha and Yang, Jihan and Yang, Shusheng and Iyer, Adithya and Pan, Xichen and Wang, Austin and Fergus, Rob and LeCun, Yann and Xie, Saining},
  title = {{Cambrian-1}: A Fully Open, Vision-Centric Exploration of Multimodal {LLMs}},
  booktitle = {Advances in Neural Information Processing Systems},
  year = {2024},
  url = {https://arxiv.org/abs/2406.16860}
}

@inproceedings{song2025robospatial,
  author = {Song, Chan Hee and Blukis, Valts and Tremblay, Jonathan and Tyree, Stephen and Su, Yu and Birchfield, Stan},
  title = {{RoboSpatial}: Teaching Spatial Understanding to {2D} and {3D} Vision-Language Models for Robotics},
  booktitle = {Proceedings of the IEEE/CVF Conference on Computer Vision and Pattern Recognition (CVPR)},
  pages = {15768--15780},
  year = {2025}
}

@inproceedings{yang2026mmsi,
  author = {Yang, Sihan and Xu, Runsen and Xie, Yiman and Yang, Sizhe and Li, Mo and Lin, Jingli and Zhu, Chenming and Chen, Xiaochen and Duan, Haodong and Yue, Xiangyu and Lin, Dahua and Wang, Tai and Pang, Jiangmiao},
  title = {{MMSI-Bench}: A Benchmark for Multi-Image Spatial Intelligence},
  booktitle = {International Conference on Learning Representations},
  year = {2026},
  url = {https://arxiv.org/abs/2505.23764}
}

@article{ma2026causalspatial,
  author = {Ma, Wenxin and Wang, Chenlong and Yuan, Ruisheng and Chen, Hao and Dai, Nanru and Qian, Chengxin and Yang, Yijun and Chen, Qi and Wang, Zhaoyang and Zhou, S. Kevin and Xie, Jianwen and Yuille, Alan and Chen, Jieneng},
  title = {{CausalSpatial}: A Benchmark for Object-Centric Causal Spatial Reasoning},
  journal = {arXiv preprint arXiv:2601.13304},
  year = {2026},
  url = {https://arxiv.org/abs/2601.13304}
}

@article{gemini2025robotics,
  author = {{Gemini Robotics Team}},
  title = {{Gemini Robotics}: Bringing {AI} into the Physical World},
  journal = {arXiv preprint arXiv:2503.20020},
  year = {2025},
  url = {https://arxiv.org/abs/2503.20020}
}

@article{grid2026agentic,
  author  = {{Grid Robotics} and Lan, Qingfeng and Li, Duo and Li, Siyao and Lyu, Yiheng and Lu, Shijian and Qi, Zhenghao and Wang, Shizun and Wang, Xinchao and Yang, Ming and Yang, Zhiqin and Yang, Zuhao and Yu, Tao},
  title   = {Envisioning Agentic Robotics: A New Era of Robotic Systems},
  journal = {arXiv preprint arXiv:2611.18359},
  year    = {2026}
}

@article{fu2026capx,
  author  = {Fu, Letian and Yu, Justin and El-Refai, Karim and Kou, Ethan and Xue, Haoru and Huang, Huang and Xiao, Wenli and Wang, Guanzhi and Niu, Dantong and Li, Fei-Fei and Shi, Guanya and Wu, Jiajun and Sastry, Shankar and Zhu, Yuke and Goldberg, Ken and Fan, Linxi},
  title   = {{CaP-X}: A Framework for Benchmarking and Improving Coding Agents for Robot Manipulation},
  journal = {arXiv preprint arXiv:2603.22435},
  year    = {2026}
}

@article{zhu2020robosuite,
  author  = {Zhu, Yuke and Wong, Josiah and Mandlekar, Ajay and Mart{\'i}n-Mart{\'i}n, Roberto and Joshi, Abhishek and Lin, Kevin and Maddukuri, Abhiram and Nasiriany, Soroush and Zhu, Yifeng},
  title   = {robosuite: A Modular Simulation Framework and Benchmark for Robot Learning},
  journal = {arXiv preprint arXiv:2009.12293},
  year    = {2020}
}

@article{yang2025cambrians,
  author  = {Yang, Shusheng and Yang, Jihan and Huang, Pinzhi and Brown, Ellis and Yang, Zihao and Yu, Yue and Tong, Shengbang and Zheng, Zihan and Xu, Yifan and Wang, Muhan and Lu, Daohan and Fergus, Rob and LeCun, Yann and Fei-Fei, Li and Xie, Saining},
  title   = {{Cambrian-S}: Towards Spatial Supersensing in Video},
  journal = {arXiv preprint arXiv:2511.04670},
  year    = {2025}
}

@article{roboduo2026,
  title = {{RoboDuo}: Attempt, Check and Atomic Recovery through Code for Vision-Language-Action Models},
  author = {Jie Wang and others},
  journal = {arXiv:2610.34108},
  year = {2026}
}

@article{seek2026,
  title = {{SEEK}: Self-Evolution through Execution Knowledge for Agentic Robot Manipulation},
  author = {Zeyang Guan and others},
  journal = {arXiv:2611.33915},
  year = {2026}
}

@article{robodyna2026,
  title = {{RoboDyna}: A Benchmark for Evaluating Robotic Manipulation under Physically Grounded Dynamics},
  author = {Zhiyuan Li and others},
  journal = {arXiv:2611.26969},
  year = {2026}
}

@misc{geuter2026releasinginnerjevsimple,
  title = {Releasing the Inner {Jev}: A Simple Recipe for Open Decision Models},
  author = {Jonathan Geuter and Andrew Cheng and David Alvarez-Melis},
  year = {2026},
  eprint = {2610.17205},
  archivePrefix = {arXiv},
  primaryClass = {cs.AI},
  url = {https://arxiv.org/abs/2610.17205}
}

@misc{allebee2026jevk5,
  author = {{allebee}},
  title = {{JevK5}: An Open-Weight {Jev} Alternative},
  year = {2026},
  howpublished = {GitHub repository},
  url = {https://github.com/allebee/jevk5}
}

@misc{marosi2026decider,
  author = {Marosi, Mark},
  title = {decider: One-Pass Typed Decisions with Calibrated Probabilities},
  year = {2026},
  howpublished = {GitHub repository},
  url = {https://github.com/Mapika/decider}
}
